\ifdefined\XeTeXversion\else\pdfoutput=1\fi
\documentclass{article}
\usepackage{microtype}
\usepackage{graphicx}
\usepackage{subcaption}
\usepackage{booktabs}
\usepackage{array}
\usepackage{xcolor}
\usepackage{enumitem}
\usepackage{hyperref}

\usepackage{iftex}
\ifXeTeX\usepackage[T1]{fontenc}\fi
\usepackage[preprint]{icml2026}
\makeatletter\renewcommand{\ICML@preprint}{\textit{Preprint.}}\makeatother %
\hypersetup{pdftitle={Bridging the Gap Between Predictiveness and Steerability on Verifiable Tasks},
  pdfauthor={Ian Li, Loris D'Antoni, Rose Yu}, pdfsubject={}}

\usepackage{amsmath}
\usepackage{amssymb}
\usepackage{mathtools}
\usepackage{amsthm}
\usepackage[capitalize,noabbrev]{cleveref}

\theoremstyle{plain}
\newtheorem{theorem}{Theorem}[section]
\newtheorem{proposition}[theorem]{Proposition}
\newtheorem{corollary}[theorem]{Corollary}

\theoremstyle{definition}

\theoremstyle{remark}
\newtheorem{remark}[theorem]{Remark}

\graphicspath{{figures/}}
\newcommand{\E}{\mathbb{E}}
\newcommand{\Cov}{\operatorname{Cov}}
\newcommand{\Var}{\operatorname{Var}}
\newcommand{\R}{\mathbb{R}}
\newcommand{\clip}{\operatorname{clip}}
\newcommand{\KL}{\operatorname{KL}}
\newcommand{\G}{\widehat{G}} %
\newcommand{\method}{RGS}
\newcommand{\methodlong}{reward-gradient steering}
\newcommand{\one}{\method{}-1}
\newcommand{\rl}{\method{}-RL}

\icmltitlerunning{Predictiveness and Steerability on Verifiable Tasks}

\begin{document}

\twocolumn[
  \icmltitle{Bridging the Gap Between Predictiveness and Steerability\\ on Verifiable Tasks}

  \icmlsetsymbol{equal}{*}
  \begin{icmlauthorlist}
    \icmlauthor{Ian Li}{ucsd}
    \icmlauthor{Loris D'Antoni}{ucsd}
    \icmlauthor{Rose Yu}{ucsd}
  \end{icmlauthorlist}
  \icmlaffiliation{ucsd}{Department of Computer Science and Engineering, University of California San Diego, La Jolla, CA, USA}
  \icmlcorrespondingauthor{Ian Li}{i6li@ucsd.edu}
  \icmlkeywords{activation steering, representation engineering, reinforcement learning, language models, Fisher information}
  \vskip 0.3in
]

\printAffiliationsAndNotice{}

\begin{abstract}
Activation steering usually builds its vector from activation statistics, such as the mean difference between activations on successful and failed outputs, on the premise that a direction that predicts success will also produce it. On the verifiable tasks we study, this premise often fails: directions built from activation statistics yield little improvement in accuracy and are nearly orthogonal to the direction that improves it. We explain this gap between predictiveness and steerability with a first-order account. To first order, an edit changes expected reward by its inner product with the reward gradient with respect to the edit parameters. One backward pass over scored completions estimates this gradient. The estimate predicts initial steering effects across 58 settings that span behavioral and verifiable tasks, and factoring the inner product separates two ways a direction can fail: it may barely move the output (low potency), or move it in a way unrelated to the reward (low Fisher alignment). Statistic directions fall short of the gradient in both factors: their potency is about that of random directions, and their absolute Fisher alignment is about a fifth of the estimated gradient's, the larger of the two deficits. Steering along the estimated gradient closes much of the gap without iterative optimization. Across five verifiable tasks and nine models from 0.6B to 14B parameters, steering along this one-pass estimate improves the accuracy point estimate in all 45 task--model pairs, by 13.9 percentage points on average, and recovers a median 50\% of the gain of LoRA at the same layers, against 7\% for the best activation statistic.
\end{abstract}

\section{Introduction}
\label{sec:intro}

Activation steering changes a language model without changing its weights: a vector is added to an internal activation during generation. The vector is usually estimated from the model's own activations. One collects activations on outputs with and without a property and takes their mean difference \citep{li2023iti,rimsky2024caa,turner2023actadd}, a principal direction of the paired differences \citep{zou2023repe}, or a rotation between the two groups \citep{angular}. Prior work reports successful interventions on behavioral properties such as refusal \citep{arditi2024refusal,rimsky2024caa} and truthfulness \citep{li2023iti}, but substantially weaker effects on outcomes checked by a verifier, such as a program passing its tests \citep{xie2025sae,kirtania2025theorem,venhoff2025thinking}.

\begin{figure*}[t]
  \centering
  \begin{minipage}[b]{0.572\textwidth}\centering\includegraphics[width=\linewidth]{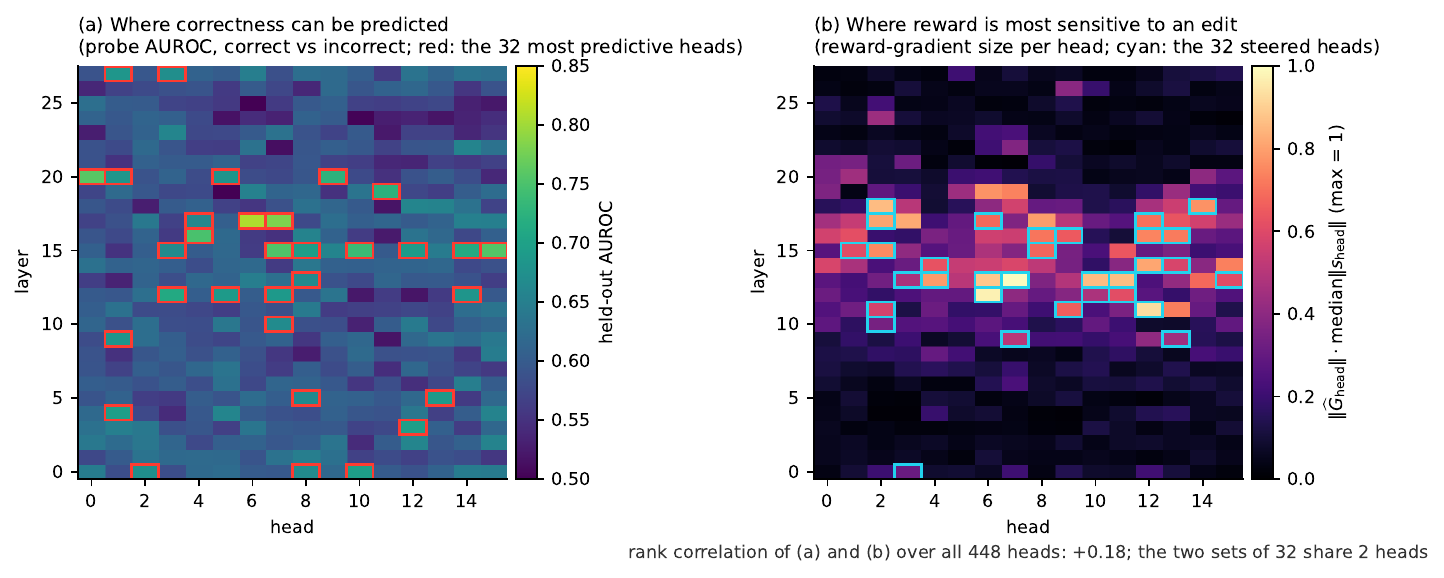}\end{minipage}\hfill
  \begin{minipage}[b]{0.408\textwidth}\centering\includegraphics[width=\linewidth]{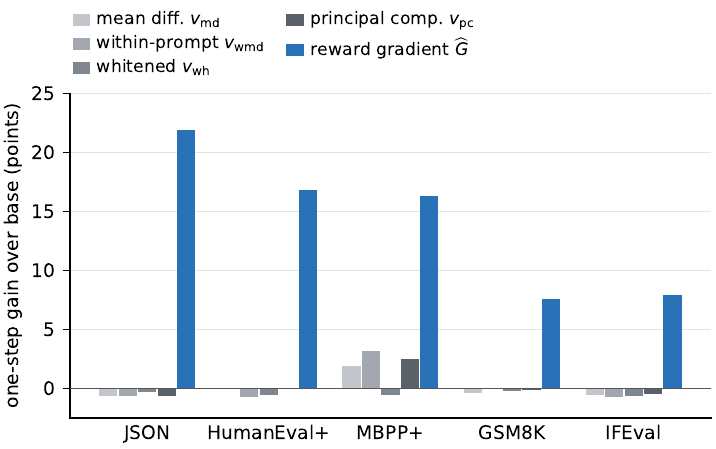}\end{minipage}
  \caption{\textbf{Predictiveness and reward sensitivity identify different heads and directions.} (a, b) All 448 heads (layer $\times$ head) of Qwen3-1.7B-Base on JSON extraction. (a) Predictiveness: held-out AUROC of a linear correctness probe on each head's output; red boxes, the 32 most predictive heads. (b) Sensitivity to an edit: the reward gradient's norm at each head, scaled by the head's typical activation norm; cyan boxes, the 32 heads we steer (\Cref{sec:site}). (c) One-step test gain of each direction at those 32 heads, pooled over three draws of the training completions. Statistic directions have $|\cos|<0.04$ with $\G$ and change accuracy by at most 3 points; $\G$ gains 8--22.}
  \label{fig:heads}\label{fig:direction}
\end{figure*}

Activation statistics measure \emph{predictiveness}: how well the state predicts whether the output will succeed. Steering needs \emph{steerability}: how much a permitted edit to the state raises the chance of success. The two come apart. A state can encode the difficulty of the prompt, a decision already taken, or the consequence of an earlier error; a probe can exploit all of these signals without identifying an effective intervention. Conversely, the edit that raises reward can lie along a direction in which activations hardly vary, and a mean difference or principal component may fail to identify it. Predictiveness and reward sensitivity can also identify different heads: on JSON extraction a head's predictiveness and its sensitivity to an edit have rank correlation $0.18$, and the 32 most predictive heads share only 2 with the 32 we steer (\Cref{fig:heads}a,b). The two criteria thus identify different heads; their relative effectiveness as intervention sites varies across settings (\Cref{sec:site}). The larger difference lies in the direction. At the same heads, from the same data, every direction built from activation statistics is nearly orthogonal to the reward gradient and barely moves accuracy, while the gradient gains 8--31 points (\Cref{fig:heads}c; \Cref{tab:e1}).

We give a first-order account of this gap (\Cref{sec:theory}). To first order, the reward gain of an edit is its inner product with the gradient of expected reward with respect to the edit parameters. One backward pass over scored completions of the base model estimates that gradient, and the estimate predicts the initial effect of candidate directions without decoding under each intervention. The inner product with the gradient factors exactly into four terms: the task's within-prompt reward standard deviation, the edit's \emph{potency} (how far it moves the output distribution, measured by the Fisher information of the steering family), its \emph{Fisher alignment} with the natural gradient, and a \emph{site} term that characterizes the maximum local gain under a KL budget. Predictiveness depends on activation covariance; steering depends on the potentially distinct Fisher geometry of the intervention family.

We test the account in 58 experimental settings spanning seven models and eight tasks, from A/B choices and open continuations to verifiable tasks (\Cref{sec:tests}). The predicted initial slope of the reward curve matches the measured one (slope $0.86$, $r=0.95$; \Cref{fig:law}); reversing the estimated gradient reverses the sign of the observed gain in the control experiments, and directions made of the gradient's half-bank noise gain little or lose (\Cref{fig:controls}). Statistic directions fall short of the gradient in both potency and Fisher alignment: their potency is about that of random directions, and alignment accounts for the larger deficit (\Cref{fig:mechanism}). Their first-order efficiency predicts which of them work: on some behavioral tasks they recover part of the gradient's gain, on the verifiable tasks almost none. Verifiable tasks provide a revealing setting for this gap: success is automatically scored, and the statistics recover little of the gradient's gain. The gap also appears on two behavioral tasks, TruthfulQA and sentiment (\Cref{tab:families}), so its scope extends beyond verifiable tasks. The causes of this cross-task variation remain open.

The first-order account also motivates a choice of steering direction. We estimate the steering vector from the reward gradient itself, with one backward pass over scored completions of the base model at a fixed set of attention heads. This is the score-function estimate of the gradient, computed once and never iterated. We add it with a strength read off the state, so that it acts where the model is on task and is damped elsewhere. We call the result \methodlong{} (\method{}): the one-pass estimate, deployed at a strength chosen on development data, gives \one{}, and reinforcement learning on the same vector, backbone frozen, gives \rl{}. We evaluate it on five verifiable tasks (JSON extraction, HumanEval+, MBPP+, GSM8K, IFEval) and nine base models from 0.6B to 14B parameters, against four activation-statistic methods given the same labeled completions, with LoRA at the same layers as a reference for the gain from weight adaptation (\Cref{sec:bridge,sec:experiments}). Our contributions are:
\begin{itemize}[leftmargin=*,itemsep=1pt,topsep=2pt]
\item We show that an edit's first-order gain is its inner product with the reward gradient, so that one gradient estimate predicts the initial effect of candidate directions, and we decompose this gain into four factors that distinguish possible sources of steering failure.
\item Across seven models and eight behavioral and verifiable tasks, the predicted initial effects agree with the measured effects in pooled analyses, and statistic directions show random-level potency and a larger deficit in Fisher alignment than in potency relative to the gradient.
\item Steering along the one-pass gradient estimate (\one{}) recovers a median 50\% of LoRA's gain across 45 verifiable task--model cells without iterative optimization, against 7\% for the best activation statistic.
\end{itemize}
\section{Predictiveness is not steerability}
\label{sec:theory}\label{sec:background}

Activation-statistic methods choose a steering direction by what the state predicts. This section characterizes the reward gain of an intervention. We separate predictiveness from steerability, show how one gradient estimate predicts the initial effects of candidate edits, factor the gain into four terms, and use the factors to explain why and when statistic directions fail. For proofs and full statements, see \Cref{app:theory}.

\subsection{Predictiveness versus steerability}
\label{sec:family}\label{sec:intervention}\label{sec:predictiveness}\label{sec:gain}
Fix a site inside the network and let $s_t$ be its activation, or \emph{state}, at generation step $t$. In this paper the site is a set $\mathcal H$ of attention heads: at each selected layer, $s_t$ is the concatenation of the selected heads' outputs at position $t$, taken before the output projection $W_o$. A steering edit adds a fixed vector $b\in\R^D$, $D=\sum_{h\in\mathcal H}d_h$, scaled by a gate $g(s_t)\in[0,1]$:
\begin{equation}
 \widetilde s_t=s_t+g(s_t)\,b,
 \label{eq:forward}
\end{equation}
from the last prompt token through every generated token, with the backbone frozen. The vector is the same at every position; only its strength varies (\Cref{sec:gate}). Static steering is the case $g\equiv1$, and \Cref{app:fulltheory} gives the general family. We write $p_b(y\mid q)$ for the distribution of a completion $y$ given a prompt $q$ under the edit, and $p_0$ for the base model. A verifier scores each completion with a reward $R(q,y)\in\{0,1\}$. The natural criterion for any steering choice is the expected reward
\begin{equation}
  J(b)=\E_{q\sim\mathcal D,\;y\sim p_b(\cdot\mid q)}\big[R(q,y)\big].
  \label{eq:objective}
\end{equation}

Standard methods choose the direction from the model's own activations on labeled outputs: a contrast between activations on outputs with and without the property, such as a mean difference, a principal component or a rotation \citep{rimsky2024caa,li2023iti,zou2023repe,angular}. In ITI, the site consists of heads at which a probe for the property is most accurate \citep{li2023iti}. $J$ enters, if at all, only through a layer sweep and a scalar strength. The premise is that if an activation predicts the property, moving toward the region that predicts it should produce it. Establishing this inference requires information about the effect of an intervention.

The mean difference $\mu_1-\mu_0$, with $\mu_r=\E[s\mid R=r]$, is proportional to the covariance $\Cov(s,R)$. It measures a linear association between the state and the reward. Pooled over prompts, this covariance splits into a between-prompt part, which reflects differences such as difficulty, topic and format, and a within-prompt part, which reflects variation among continuations of one prompt (\Cref{prop:decomp}). The within-prompt term remains an observational association. A state computed from the prefix up to step $t$ covaries with the reward exactly as it covaries with that prefix's expected reward $V_t$: $\Cov(s_t,R)=\Cov(s_t,V_t)$. Thus, the within-prompt term captures an association with the expected reward conditional on the prefix; the effect of editing its representation is a separate quantity.

Steerability asks how much an edit raises $J$. Let $G=\nabla_bJ(b)|_{b=0}$. The first-order approximation is $J(b)-J(0)\approx G^\top b$. For a small edit of fixed Euclidean norm, the first-order optimal direction is $G$ (when $G\ne0$), and the directional derivative along a unit vector $v$ is $G^\top v$. Predictiveness alone does not determine this quantity. In a simple example, every coordinate of a $d$-dimensional activation decodes $R$ almost perfectly, but only one of them affects the output, so the mean difference has cosine $1/\sqrt d$ with $G$ (\Cref{app:counterexample}).

Predictiveness does not imply steerability, even after differences between prompts are removed: a state can predict success without yielding an effective steering direction.

\subsection{Predicting the effect of an edit}
\label{sec:onestep}\label{sec:tests}\label{sec:law}
One backward pass estimates $G$. Let $\gamma_t$ be the gradient of a completion's log-likelihood under $p_0$, at the sampling temperature, with respect to $s_t$. One backward pass gives it at every position. With the \emph{advantage} $A=R-\E[R\mid q]$, the score of the edit and the reward gradient are
\begin{equation}
  \Gamma=\nabla_b\log p_b(y\mid q)\big|_{b=0}=\sum_t g(s_t)\,\gamma_t ,
  \qquad G=\E[A\,\Gamma].
  \label{eq:score}
\end{equation}
We estimate $G$ from a \emph{bank}: $N_q$ training prompts with $K$ completions each, $N=N_qK$ in all, sampled from the base model and scored by the verifier. Completion $i$ gets the advantage $A_i=R_i-\bar R_q$, its reward minus the mean reward of the sampled completions for its prompt, and
\begin{equation}
 \G=\frac{1}{N}\sum_{i=1}^{N}A_i\,\Gamma_i
 \label{eq:estimate}
\end{equation}
is a score-function estimate of $G$ (the group-mean baseline rescales its expectation; \Cref{app:baseline}). It takes one pass over the bank and updates no weight. For every direction $v$, we use the same layerwise scaling:
\begin{equation}
 b_l(\rho)=\rho\,m_l\,v_l/\|v_l\|_2,\qquad m_l=\operatorname{median}_t\|s_{l,t}\|_2,
 \label{eq:step}
\end{equation}
where $v_l$ and $s_{l,t}$ are the blocks of layer $l$'s selected heads. Each layer's edit thus has norm $\rho$ times the layer's median activation norm, with one strength $\rho$ for all layers.

\begin{proposition}[First-order law]
\label{prop:law}
Assume $J$ has a locally Lipschitz gradient and $v_l\ne0$ at each edited layer. Deploy any direction $v$ by \Cref{eq:step}. Then $J(b(\rho))=J(0)+\rho\,S(v)+O(\rho^2)$, where $S(v)=\sum_l m_l\langle v_l/\|v_l\|,\,G_l\rangle$ and $G_l$ is the block of $G$ at layer $l$.
\end{proposition}
Replacing $G$ by $\G$ estimates each direction's initial slope $\widehat S(v)$ before decoding (\Cref{prop:slope} gives the bias corrections; for statistic directions, which are built from the same bank, the estimate is in-sample).

\begin{figure}[t]
  \centering
  \includegraphics[width=\columnwidth]{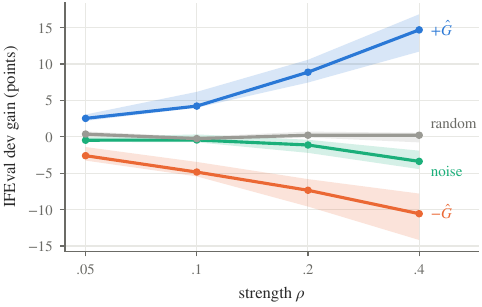}
  \caption{\textbf{Reversing the estimated gradient reverses the sign of the gain.} IFEval development gain against strength $\rho$ for $\pm\G$, the half-bank noise direction $\pm(\G_a-\G_b)$ (both signs) and an isotropic random direction: median over six models (line) and interquartile range (band). In the bank draw shown, $\G$ improves reward and $-\G$ reduces it at every plotted strength in all six models. Per-model curves and the GSM8K and JSON cells: \Cref{fig:controls_all}.}
  \label{fig:controls}
\end{figure}

We test the law on 58 settings (56 task--model pairs and two additional unfiltered continuation settings; we call each setting a cell; \Cref{app:tests}): seven base models (Qwen3 at 0.6B, 1.7B, 4B and 8B, Llama-3.2-3B, Llama-3.1-8B and Gemma-3-4B) and eight tasks in three families. The families are verifiable (JSON extraction, GSM8K, IFEval), A/B choice (two model-written evaluations, myopic reward and survival instinct, and TruthfulQA) and open continuation (sentiment and detoxification). Every cell uses the pipeline of \Cref{sec:method} (a bank of $K=4$ completions for up to 1,000 training prompts, the 32 heads chosen by leverage, and the gate). We deploy each direction by \Cref{eq:step} over a grid of $\rho$; see \Cref{app:tests} for tasks, rewards and estimators.

The first-order account predicts opposite local slopes for $\G$ and $-\G$. Under a sign-symmetric estimation-noise model, a normalized noise-only direction has zero expected first-order gain. These predictions distinguish directional effects from a generic benefit of perturbation. We test both with $-\G$ and $\pm(\G_a-\G_b)$, the difference of the gradients of two halves of the bank, in fifteen cells: IFEval and GSM8K for six models, and JSON for three. $-\G$ loses at every $\rho$ in all fifteen. On IFEval, $\G$ gains $9.8$ to $19.1$ development points at $\rho=0.4$ and $-\G$ loses $6.0$ to $18.5$, while the noise directions stay between $-8.1$ and $+2.0$ at every strength (\Cref{fig:controls}; per-model curves in \Cref{fig:controls_all}). These controls support the directional first-order account and provide evidence against a generic benefit of perturbation. Higher-order effects may also contribute at finite strengths. See \Cref{app:controls} for the second draw and other cells.

Over the 58 cells, the measured initial slope of development reward matches $\widehat S(\G)$ with slope $0.86$ and $r=0.95$. For 407 other (cell, direction) pairs, random and statistic, it matches with slope $0.84$ and $r=0.78$, and it predicts the sign in 94\% of the pairs with $|\widehat S|>0.1$ (\Cref{fig:law}). The slope estimated from the odd part of the response, $\tfrac12[J(b(\rho))-J(b(-\rho))]$ with $v=\G$ in \Cref{eq:step}, fits more closely (slope $0.91$, $r=0.97$ over 56 cells). The agreement is local and pooled. The law concerns the local slope as $\rho\to0$; gains at the deployed strength may include higher-order effects. Within tasks, GSM8K slopes remain below one, and IFEval predictions span too little to rank its seven cells (\Cref{app:law}).

One gradient estimate thus predicts the local effect of any candidate direction, including statistic and random directions. It serves both as a steering vector and as a diagnostic of initial gain, avoiding separate decoding runs for each candidate.

\subsection{What determines steerability}
\label{sec:factors}\label{sec:geometry}
At a fixed site, a direction can steer weakly for two different reasons. It may barely change what the model generates (low \emph{potency}), or it may change the generation in ways unrelated to the reward (low \emph{alignment}). Both yield small gains; factoring $\langle v,G\rangle$ distinguishes them.

Let $F=\E[\Gamma\Gamma^\top]$ be the Fisher information of the edit. It measures how far an edit moves the output distribution: $\E_q\KL(p_0\|p_b)\approx\tfrac12 b^\top Fb$. Write $\sigma_A^2=\E[A^2]$ for the reward variance within prompts, and $G_l$, $F_l$, $\Gamma_l$ for the blocks at layer $l$.
\begin{proposition}[Four factors]
\label{prop:four}
Let $F_l\succ0$, $G_l\ne0$, and $\sigma_A>0$, and let $u_l=F_l^{-1}G_l$ be the natural gradient at layer $l$. For every unit vector $v$,
\begin{equation}
\begin{aligned}
  \langle v,G_l\rangle
  ={}&\underbrace{\sigma_A}_{\text{task}}\cdot
   \underbrace{\sqrt{v^\top F_lv}}_{\text{potency}}\cdot
   \underbrace{\cos_{F_l}(v,u_l)}_{\text{Fisher alignment}}\cdot
   \underbrace{\mathcal R_l}_{\text{site}},\\
  \mathcal R_l={}&\sqrt{G_l^\top F_l^{-1}G_l}\,/\,\sigma_A\in[0,1],
\end{aligned}
  \label{eq:four}
\end{equation}
where $\|x\|_F=\sqrt{x^\top Fx}$ and $\cos_F(x,y)=x^\top Fy/(\|x\|_F\|y\|_F)$ are the norm and cosine in the geometry of $F$. $\mathcal R_l^2$ is the $R^2$ of the least-squares regression of the advantage $A$ on the score $\Gamma_l$, and $\cos_{F_l}(v,u_l)\,\mathcal R_l=\operatorname{corr}(A,\,v^\top\Gamma_l)$.
\end{proposition}
\begin{figure*}[t]
  \centering
  \includegraphics[width=\textwidth]{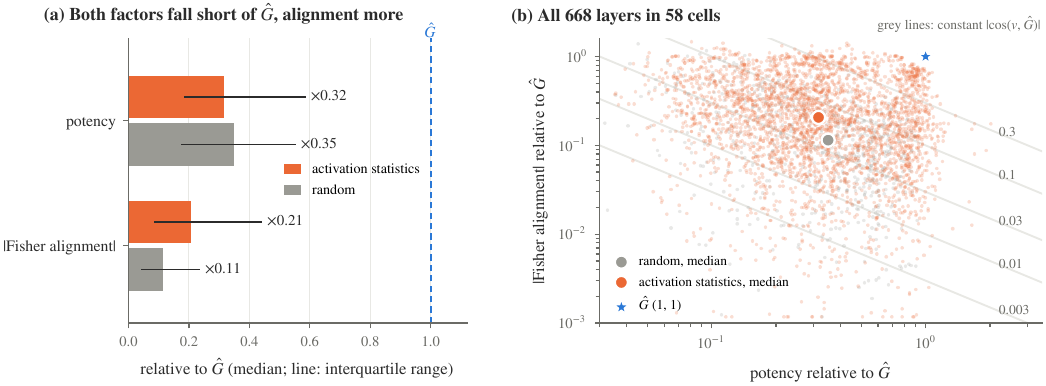}
  \caption{\textbf{Statistic directions have random-level potency, and alignment accounts for the larger deficit.} Potency and Fisher alignment (\Cref{cor:relative}) relative to $\G$ of statistic directions (mean difference, PCA, CAA and ITI contrasts) and of random directions, at 668 layers in 58 cells. Fisher alignment is taken in absolute value, $|\cos_F(v,u)|/|\cos_F(\G,u)|$; its sign in the empirical geometry, which determines the sign of the estimated local gain, is negative at about half of the statistic directions' layers and positive for $\G$ by construction. (a) Medians, with interquartile ranges. (b) Every layer, with ratios below $10^{-3}$ drawn at the lower edge; $|\cos(v,\G)|$ is the product of the two ratios, so the grey lines mark constant cosine.}
  \label{fig:mechanism}
\end{figure*}
In \Cref{eq:four}, \emph{potency} is how far an edit along $v$ moves the output distribution. \emph{Fisher alignment} is how well that movement points toward the natural gradient $u_l$, the direction that maximizes first-order gain under a fixed local KL budget. The \emph{site} factor is how much of the advantage the site's score can explain. Only potency and Fisher alignment depend on the direction; the \emph{task} and site factors are shared by every direction at the site. The site factor characterizes a local ceiling: $\sigma_A\mathcal R_l\sqrt{2\varepsilon}$ is the maximum first-order gain at layer $l$ under a local KL budget $\varepsilon$ (\Cref{prop:ceiling}). Finite-edit accuracy is a separate quantity (\Cref{app:ceiling}).

The two geometries differ. Mean-difference directions estimate a quantity proportional to $\Cov(s,R)$, and other statistic directions use related activation statistics, all in the geometry of the activation covariance. Steering is governed by $\Cov(\Gamma,A)=G$, in the geometry of $F$. Nothing ties the two together, so a predictive direction can fail through either potency or Fisher alignment.

The decomposition separates a direction that barely moves the output from one that moves it in a way unrelated to the reward, which accuracy alone cannot do.

\subsection{Why and when activation statistics fail}
\label{sec:mechanism}\label{sec:direction}
At the same 32 heads and from the same 4,000 completions, we build five statistic directions: the mean difference of token-averaged head activations, its within-prompt version, two whitened versions, and the first principal component of paired differences. We deploy each exactly as $\G$ on Qwen3-1.7B (three bank draws per task) and on nine further cells of four other models. Their $|\cos(v,\G)|$ never exceeds $0.04$. They gain at most $3.2$ points on Qwen3-1.7B and $8.6$ on any cell, and lose as often as they gain; $\G$ gains $7.6$ to $30.7$ points, with an interval above zero in all 14 cells (\Cref{fig:heads}c; \Cref{tab:e1}). With the site and data held fixed, the gap reflects the choice of direction. Removing the between-prompt term by prompt-centering, or whitening, does not close the gap in the settings we test (\Cref{app:site}).

Relative to $\G$, a direction's cosine splits exactly into a potency ratio and a Fisher-alignment ratio (\Cref{cor:relative}). The median relative potency and absolute Fisher alignment of statistic directions are $0.32$ and $0.21$; the corresponding random-direction medians are $0.35$ and $0.11$ (\Cref{fig:mechanism}a). Statistic directions are thus about as potent as random ones, and their median absolute alignment exceeds that of random directions. In a descriptive covariance-based decomposition, alignment receives 79\% of the variance of $\log|\cos(v,\G)|$ across cells, layers and statistic directions: this log cosine is the sum of a log potency ratio and a log alignment ratio, and each term is credited with its covariance with the sum, divided by the sum's variance (\Cref{fig:mechanism}b; \Cref{app:geometry}). The share is $0.70$ to $0.79$ depending on whether near-zero alignments are kept. Directions of high activation variance are no more output-sensitive than others: the top-95\% variance subspace of the activations holds the share of $\operatorname{tr}F$ that its dimension predicts (ratio $1.05$; \Cref{app:geometry}). These Fisher quantities are estimated in-sample, from the same bank that gives $\G$, so the comparison may favor the estimated gradient (\Cref{app:setup40}).

Fisher alignment alone does not separate the task families: the median statistic direction's alignment is $1.4$ to $2.3$ times that of a random direction in every family, verifiable tasks included (\Cref{app:geometry}). What tracks the share of $\G$'s gain that a statistic direction recovers is its first-order efficiency $\widehat S(v)/\widehat S(\G)$, with Spearman $0.83$ over 333 pairs in which $\G$ gains at least three points (\Cref{fig:boundary}). Efficiency reaches $0.16$ on behavioral tasks and at most $0.04$ on the verifiable ones we test. Over the eight tasks, $\G$ gains in 56 of 56 cells and beats the best statistic direction, picked on test, in 55 (\Cref{fig:spectrum}). \Cref{tab:families} summarizes the tasks: the best statistic recovers $0.33$ to $0.69$ of $\G$'s gain on myopic reward, survival instinct and detoxification, but at most $0.08$ on TruthfulQA, sentiment and the three verifiable tasks.

\begin{table}[t]
\centering\footnotesize
\setlength{\tabcolsep}{3.5pt}
\caption{\textbf{Where statistic directions recover part of the gradient's gain.} Median over the seven models of \Cref{sec:tests}, per task: test gain (points) of $\G$ and of the best statistic direction, picked on test (a retrospective comparison favorable to the statistics; deployment requires a separate selection rule); the share of $\G$'s gain that this direction recovers; and the highest first-order efficiency $\widehat S(v)/\widehat S(\G)$ among the statistic directions. Share and efficiency use the cells where $\G$ gains at least three points (all but one GSM8K and two IFEval cells). See \Cref{fig:spectrum,fig:boundary} for individual models.}
\label{tab:families}
\begin{tabular}{@{}llrrrr@{}}
\toprule
family & task & $\G$ & best stat. & share & efficiency \\
\midrule
A/B choice & myopic reward & 32.5 & 13.2 & 0.54 & 0.075 \\
 & survival instinct & 14.0 & 4.5 & 0.33 & 0.051 \\
 & TruthfulQA & 21.9 & 1.2 & 0.07 & 0.018 \\
\midrule
continuation & sentiment & 42.1 & 1.1 & 0.03 & 0.013 \\
 & detoxification & 14.7 & 10.7 & 0.69 & 0.073 \\
\midrule
verifiable & JSON & 21.1 & 0.4 & 0.02 & 0.007 \\
 & GSM8K & 7.8 & 0.7 & 0.08 & 0.022 \\
 & IFEval & 12.8 & $-0.3$ & $-0.02$ & $-0.003$ \\
\bottomrule
\end{tabular}
\end{table}

Statistic directions fall short of the reward gradient in both factors, with about random-level potency and a larger deficit in Fisher alignment, and their first-order efficiency predicts how much of the gradient's gain they recover: part of it on some behavioral tasks, almost none on the verifiable tasks we test. What to steer along then depends on the budget. For a fixed Euclidean norm, the reward gradient gives the optimal local direction (with \Cref{eq:step}, each layer follows its own gradient block); for a fixed local KL budget, the natural gradient gives the optimal local direction when the Fisher matrix is positive definite; and when $G$ must be estimated from finitely many completions, the Euclidean step can still be preferable (\Cref{prop:steps}). \Cref{sec:bridge} builds a method on the estimate $\G$ and explains this choice, and \Cref{sec:experiments} asks how much of a weight update's gain one local gradient estimate recovers on verifiable tasks.
\section{Bridging the gap with the reward gradient}
\label{sec:bridge}
\label{sec:method}
\method{} steers along the reward gradient itself. It adds one vector $b$ to the outputs of a fixed set of attention heads, with a scalar strength $g(s_t)\in[0,1]$ read off the state (\Cref{eq:forward}). Each of its choices is made by $J$ or by the activations alone: the site is selected using a reward-sensitivity proxy, the direction is the gradient estimate $\G$ of \Cref{eq:estimate}, and the strength is fitted from unlabeled activations. Deploying $\G$ by \Cref{eq:step}, with $\rho$ chosen on development data, is \one{}. Besides the backward pass that estimates $\G$, \one{} needs the bank of scored completions, a separate backward pass on a smaller sample to choose the site, and a search over $\rho$ on development problems; none requires iterative optimization of the steering vector.

\paragraph{What the direction does.}
A statistic direction moves the activations toward those associated with success. $\G$ instead moves the generation distribution toward the successful completions. $G$ is the negative gradient at $b=0$ of the KL divergence from the success-conditioned base model, $p^*(y\mid q)\propto p_0(y\mid q)R(q,y)$, to the steered model, with each prompt weighted by its success rate; $p^*$ is defined only for prompts with positive success probability, and prompts with none contribute zero (\Cref{app:identities}). This interpretation concerns the first step toward $p^*$; the ability of a single vector to reach it remains open.

\paragraph{Site.}
\label{sec:site}
We use a fixed set of $k$ attention heads per model and task, chosen before any adaptation by their \emph{leverage}: the reward-weighted gradient of a linear edit $s_h\mapsto s_h+W_hs_h$ of head $h$'s output at $W_h=0$,
\begin{equation}
 \ell_h=\Big\|\sum_iA_i\sum_t\gamma_{h,i,t}\,s_{h,i,t}^\top\Big\|_F ,
 \label{eq:leverage}
\end{equation}
where $\gamma_{h,i,t}$ is the block of completion $i$'s $\gamma_t$ at head $h$. It is computed once per model and task by one backward pass in the unedited model on its own small sample (256 training prompts with eight completions, keeping the 66 to 209 prompts whose rewards are not all equal), summed over every position, prompt included. It ranks heads much like the sensitivity map of \Cref{fig:heads}b (rank correlation $0.81$--$0.89$; \Cref{app:site}); its trace is the first-order head-importance estimate of \citet{michel2019sixteen} and attribution patching \citep{syed2023attribution,kramar2024atp} with the reward as objective. Since the edit enters the residual stream through the selected columns of $W_o$, a head can be an effective site because those columns span useful directions. Leverage is a practical site-selection criterion whose relative effectiveness varies: for \one{}, probe-ranked or even random heads do as well or better on several cells, while after RL the leverage heads are at least as good as every alternative on the cells tested (\Cref{app:site}).

\paragraph{Why a Euclidean step.}
\label{sec:steps}
\Cref{sec:theory} measures alignment in the geometry of $F$, so the natural step $F^{-1}\G$ is an obvious alternative to $\G$. With $G$ and $F$ known, the natural step is first-order optimal under a local KL budget (\Cref{prop:steps}). The control experiments motivate such a budget: directions with similar Euclidean norms can differ substantially in potency and reward degradation (\Cref{app:controls}). Estimating $G$ from $N\approx d$ completions changes the comparison. Under the noise model and concentration assumptions of \Cref{prop:steps}, the estimate's noise has covariance proportional to $F$. The natural step multiplies the noise by $F^{-1}$, reducing its concentration in high-Fisher-eigenvalue directions; the Euclidean step retains this spectral concentration. When the signal is sufficiently concentrated in high-Fisher-eigenvalue directions, the Euclidean step can devote a larger share of its local KL budget to signal. In our cells, the natural step as we implement it recovers a median 34\% of LoRA's gain (\Cref{eq:recovery}), against 50\% for \one{} over the same 45 cells; the comparison varies by task, and \Cref{app:natural} gives the exceptions and the estimation diagnostics. We therefore deploy $\G$ by the Euclidean step of \Cref{eq:step}.

\paragraph{Gating the edit to the task.}
\label{sec:gate}
A static vector is added at every position the model processes, but it is estimated and tuned on the task's own prompts and completions, and that is where it should act; a deployed model also reads a system prompt, a quoted passage, ordinary prose, or another task altogether. We therefore scale the edit by a linear readout of how on-task the current state is,
\begin{equation}
 g(s)=\clip(w^\top s,\,0,\,1),
 \label{eq:gate}
\end{equation}
with $w\in\R^D$ fitted once from base-model activations and frozen. With $\mu_T$, $\Sigma_T$ the mean and covariance of activations on task prompts and $\mu_G$ the mean on general text, neither needing correctness labels, we choose the readout that minimizes task-prompt variance, with unclipped mean one on task prompts and zero on general text:
\begin{equation}
 w=\arg\min_{w^\top\mu_T=1,\;w^\top\mu_G=0}\ w^\top(\Sigma_T+\lambda I)\,w,
 \label{eq:gatefit}
\end{equation}
which has a closed form (\Cref{app:gate}). A linear readout suffices because whether a position belongs to the task is linearly decodable from almost any head (\Cref{app:gate}). The same gate is used to estimate $\G$, in RL and at inference. It leaves on-task accuracy essentially unchanged and mainly reduces prediction drift on general text (\Cref{sec:gatefx}).

\paragraph{Refining the vector with RL.}
\label{sec:rl}
Starting from the one-step vector $b_1=b(\rho)$ of \Cref{eq:step}, we maximize $J(b)$ by on-policy REINFORCE with a per-prompt group-mean baseline and no KL penalty, training only $b$ with the gate fixed. We call this \rl{}. It optimizes the same parameters with a larger budget, so \one{} and \rl{} are one method at two budgets. At inference either adds one gate evaluation and one vector addition per edited layer; there is no test-time verifier or search.

\Cref{sec:experiments} compares three budgets against LoRA at the same layers: activation statistics from the same bank, one gradient estimate (\one{}), and iterative vector optimization (\rl{}).
\section{Experiments}
\label{sec:experiments}

\subsection{Setup}
\label{sec:setup}
\paragraph{Models and tasks.}
Nine base checkpoints: Qwen3-Base at 0.6B, 1.7B, 4B, 8B and 14B; Llama-3.2-3B and Llama-3.1-8B; and the text decoders of Gemma-3-4B and Gemma-3-12B. Five tasks with automatic checks: JSON extraction (1,600 held-out records, valid and exact), HumanEval+ and MBPP+ (164 and 378 problems, all EvalPlus tests; \citealp{liu2023evalplus}), GSM8K (1,319 problems, exact answer; \citealp{cobbe2021gsm8k}) and IFEval (541 prompts, strict; \citealp{zhou2023ifeval}). Adaptation data are the JSON training split, KodCode for the two coding tasks, 3,000 GSM8K training problems and 3,000 RLVR-IFEval prompts. GSM8K and IFEval use plain-text prompts, since the base models degenerate under a chat template (\Cref{sec:limits}). Accuracy is the mean pass rate over eight samples per problem at temperature $0.7$. RL and LoRA have three training seeds on Qwen3-1.7B and all Qwen JSON cells, LoRA also on Llama-3.1-8B HumanEval+ and MBPP+, and one elsewhere; where there are three, per-problem pass rates are averaged over seeds before resampling, so the intervals below omit seed variance; one-step vectors and baselines are deterministic given the bank. All decodes share test seeds. We report 95\% paired percentile bootstrap intervals (10,000 resamples of test problems, or the 50 record families for JSON).

\paragraph{\method{} settings.}
The bank is $N_q=1{,}000$ training prompts with $K=4$ completions each, 4,000 in total; the gradient is accumulated over it in batches. The site is the top $k=32$ heads by leverage, so $D=4{,}096$ for the Qwen3 and Llama models (head width 128) and $D=8{,}192$ for Gemma-3 (head width 256). The gate is fitted per model and task from base-model activations at the selected heads on the task's prompts and on a sample of general text (C4), without labels. The scale $\rho$ is chosen from $\{0.05,0.1,0.2,0.4\}$ (doubled at most twice when the top value wins) by pass rate on 400 development problems. RL uses 64 prompts $\times$ 8 completions per update, 200 AdamW updates at learning rate $10^{-2}$, and the best development checkpoint. \Cref{app:details} gives every remaining setting.

\paragraph{Comparators, all from the same data.}
ITI, CAA, RepE and angular steering receive the same 1,000 prompts with four scored completions each, use correctness as the contrast label, and tune their layer, multiplier, band or angle on the same development set. CAA and RepE keep their residual-stream sites; ITI is the head-level comparator. Rank-16 LoRA on $W_o$ at the same layers, trained with the same RL recipe (learning rate chosen per cell from a short bracket), is the reference for what a weight update buys. On Qwen3-1.7B it has $65{,}536$ parameters per edited layer and $0.72$M--$0.85$M in total ($0.64$M--$2.4$M across models), against $D=4{,}096$ for \method{} ($8{,}192$ on Gemma-3). \Cref{app:full} tabulates every cell.

\begin{figure*}[t]
\centering
\includegraphics[width=\textwidth]{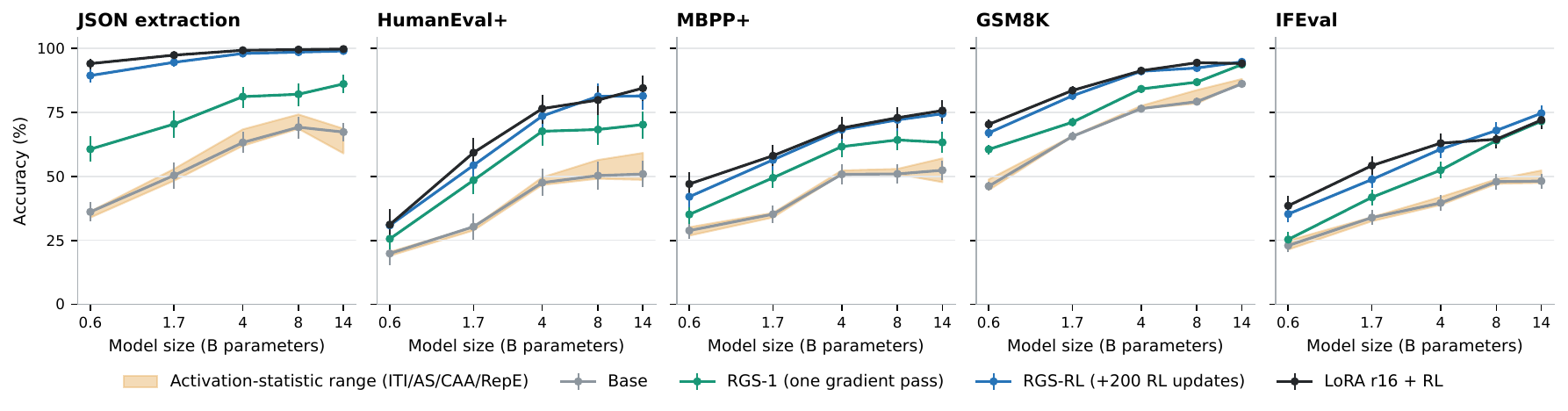}
\caption{\textbf{\one{} beats every activation-statistic method at every Qwen3 size.} Shaded: range of the four activation-statistic methods. Bars: 95\% bootstrap intervals over test problems.}
\label{fig:headline}
\end{figure*}

\begin{figure*}[t]
\centering
\includegraphics[width=\textwidth]{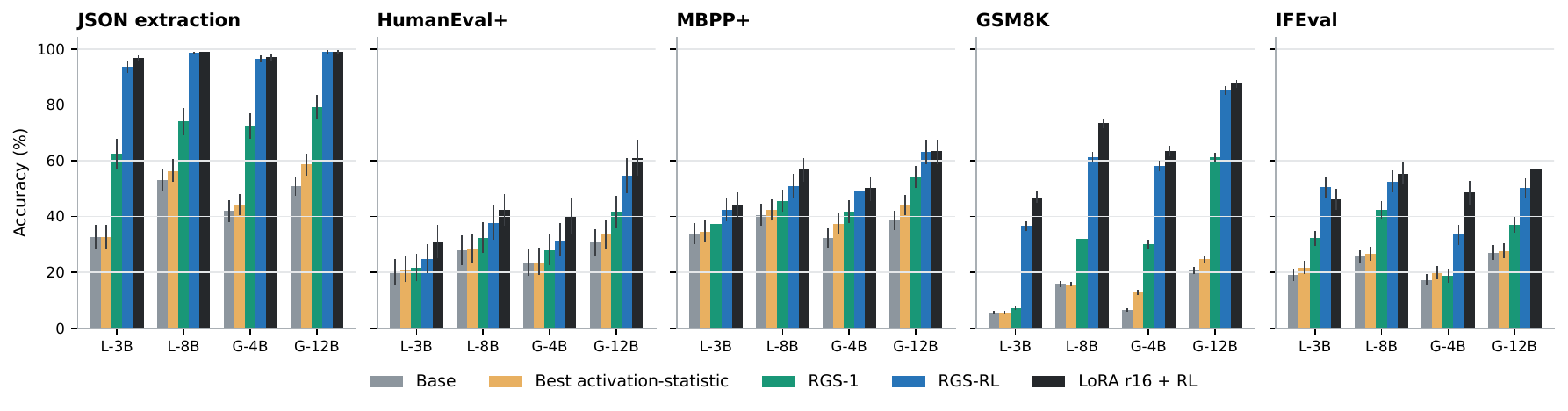}
\caption{\textbf{Llama and Gemma: \one{} beats the best activation statistic in 19 of 20 cells.} As \Cref{fig:headline}, with the per-cell best of the four statistic methods. Low GSM8K base accuracies reflect the plain-text prompt (\Cref{sec:limits}).}
\label{fig:llamagemma}
\end{figure*}

\subsection{Results}
\label{sec:results}
On Qwen3-1.7B, the four activation-statistic methods move accuracy by at most $2.5$ points, and only CAA's $+2.5$ on JSON has an interval above zero. \one{} does better, gaining $20.0$, $18.1$, $14.2$, $5.5$ and $7.9$ points on the five tasks, and 200 RL updates on the same vector do better still, coming within $1.6$ to $5.4$ points of LoRA. This ranking holds in 44 of the 45 cells; on Gemma-3-4B IFEval the best activation statistic edges out \one{} ($19.8$ vs.\ $18.8$). \Cref{fig:headline} shows every Qwen3 size and \Cref{fig:llamagemma} the Llama and Gemma models; \Cref{app:full} tabulates every cell, with intervals for Qwen3-1.7B in \Cref{tab:main}.

\begin{figure}[t]
\centering
\includegraphics[width=\columnwidth]{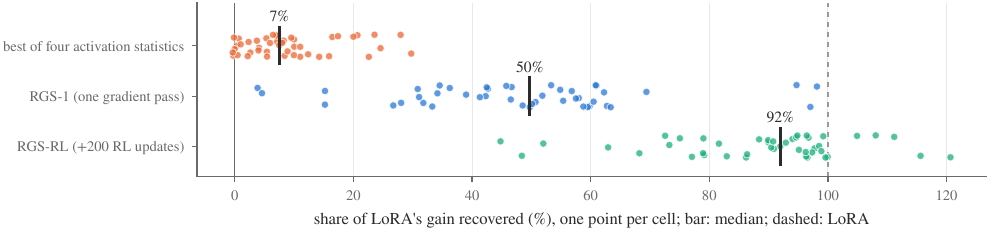}
\caption{\textbf{\one{} recovers half of LoRA's gain.} Share of LoRA's gain recovered (\Cref{eq:recovery}) in all 45 cells by the per-cell best activation statistic, by \one{} and by \rl{} (medians $0.07$, $0.50$ and $0.92$).}
\label{fig:recovery}
\end{figure}

To summarize the 45 cells on one axis, we define for each cell $c$ and method $m$ the share of LoRA's gain recovered,
\begin{equation}
 \eta_{m,c}=\frac{a_{m,c}-a_{0,c}}{a_{\mathrm{LoRA},c}-a_{0,c}},
 \label{eq:recovery}
\end{equation}
where $a$ is accuracy. All LoRA denominators are positive, and $\eta>1$ means the method exceeds that LoRA run (\Cref{fig:recovery}). The best of the four activation statistics, a retrospective per-cell maximum, has median $\eta$ of $0.07$ (IQR $[0.04,0.12]$), gains $2.4$ points on average, and stays within two points of the base model in 24 cells. \one{} raises the median to $0.50$ (IQR $[0.35,0.59]$; 95\% interval of the median $[0.46,0.52]$, resampling problems within each of the 45 cells) and gains $13.9$ points on average; it raises the point estimate in all 45 cells, with an interval above zero in 43. Two hundred RL updates raise the median to $0.92$ (IQR $[0.79,0.97]$; interval $[0.90,0.94]$), with a mean gain of $26.3$ points and every interval above zero. The aggregate results remain similar when restricting the evaluation to subsets: after excluding the two GSM8K cells whose base prompt fails (\Cref{sec:limits}), the medians are $0.50$ and $0.93$, and on the Qwen models alone $0.55$ and $0.94$. Activation statistics can yield meaningful gains (ITI gains $8.2$ on Qwen3-14B HumanEval+); on average, \one{} gains about six times as much from the same data.

The gains vary. \one{}'s improvement ranges from $1.4$ to $40.8$ points, with means over the nine models of $22.7$ (JSON), $11.4$ (HumanEval+), $9.9$ (MBPP+), $13.9$ (GSM8K) and $11.6$ (IFEval). \rl{} exceeds the LoRA point estimate in five cells, three of them with an interval above zero (Llama-3.2-3B and Qwen3-8B IFEval, Qwen3-14B GSM8K; \Cref{app:full}); it ties LoRA on Gemma-3-12B JSON and trails it by $10$--$15$ points on Llama GSM8K and Gemma-3-4B IFEval. The comparison with this rank-16 $W_o$ LoRA illustrates the trade-off between adaptation cost and accuracy: \one{} uses 4,000 scored samples and no iterative optimization (plus a site-selection pass and a development sweep over $\rho$; \Cref{app:details} gives all costs), while \rl{} and LoRA each use about $10^5$ on-policy rollouts and 200 updates.
\section{Discussion}
\label{sec:discussion}

\subsection{What the gate buys}
\label{sec:gatefx}
\begin{figure}[t]
\centering
\includegraphics[width=\columnwidth]{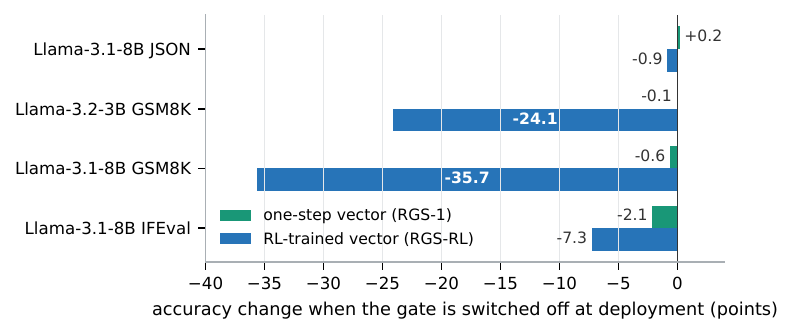}
\caption{\textbf{The gate barely matters for the one-step vector but can matter after RL.} Change in test accuracy on the four Llama cells when a vector fitted or trained with the gate is applied without it (RL vectors from one training seed). On the eight Qwen and Gemma cells, both vectors change by under 3 points (\Cref{app:gate}).}
\label{fig:gate}
\end{figure}
On-task accuracy is largely unchanged by the gate. Gated and ungated one-step vectors, each with its own development-selected scale, differ by a median of $0.0$ points over the 45 cells (range $[-3.8,2.2]$, gated minus ungated). Switching the gate off at deployment changes the one-step vector's accuracy by at most $2.1$ points on the 12 cells tested (\Cref{fig:gate}; \Cref{app:gate}). This is by design: the gate is near one on the task's own tokens ($0.86$--$0.98$ on average, with 0--2\% of tokens below $0.5$; \Cref{fig:gate_scope}), so on the task the gated vector acts almost as the static vector.

The gate reduces off-task distributional drift. On Qwen3-1.7B (\Cref{tab:e6}), the gate is near zero on general text ($0.12$--$0.18$, with 96--99\% of C4 tokens below $0.5$). Without the gate, the edit's drift on held-out C4 text (mean per-token KL from the base model) is 5 to 55 times larger for the one-step vector and 13 to 45 times larger for the RL vector. With it, the one-step vector's drift is at or below LoRA's on JSON and GSM8K and slightly above on code and IFEval, and the RL vector's drift is 1.6 to 4 times LoRA's. Five-shot MMLU stays within $0.6$ points of the base model for every gated vector except the IFEval RL vector ($-2.1$). The gate responds to broad characteristics of the text and distinguishes individual tasks only partially. The JSON gate is below $0.5$ on 93\% of other-task tokens but the IFEval gate on only 5\%, and even with the gate, the IFEval one-step vector costs 32 points on JSON and 50 on GSM8K (47 and 57 without it; \Cref{tab:leak}).

After RL, the effect of the gate varies across tasks (\Cref{fig:gate}). On nine of the 12 cells tested, switching the gate off costs under 3 points. On the two Llama GSM8K cells, where the plain-text prompt leaves the base model at $5.5\%$ and $15.8\%$ and most of the gain is format repair (\Cref{sec:errors}), the RL-trained vector depends on the gate: switching it off costs $24.1$ and $35.7$ points, and training without it from the start still ends $5.9$ and $7.5$ points lower. On Llama-3.1-8B IFEval the two numbers are $7.3$ and $1.8$, the latter within the interval. The first number measures co-adaptation with the gate; the second measures the gate's contribution to accuracy.

\subsection{What RL adds}
\label{sec:init}
Training the gated vector from zero instead of from $b_1$ reaches similar final accuracy on the 17 JSON and coding cells with both runs (\rl{} minus from-zero: median $0.1$, range $[-1.9,2.5]$), and the vector it finds is partly aligned with the one-pass gradient: cosine $0.20$--$0.43$ with $\G$ in 11 gated cells and $0.05$--$0.22$ in 4 ungated ones, against about $0.02$ for a random direction (\Cref{fig:zero}). The trained vector thus retains a component of the first-order direction. For ungated interventions, initialization can affect final accuracy, with zero initialization performing better in several settings. On Gemma-3-4B IFEval, ungated RL from zero reaches $49.9\%$, against $36.0\%$ from $b_1$ without the gate and $33.6\%$ for \rl{} (LoRA: $48.6\%$); on Llama GSM8K, starting from zero is 2 to 3 points better. Whether one-step initialization accelerates RL remains open, as we lack convergence curves. The one-step vector offers a low-cost adaptation option on its own.

\begin{figure*}[t]
\centering
\begin{subfigure}[b]{0.52\textwidth}\centering
\includegraphics[width=\linewidth]{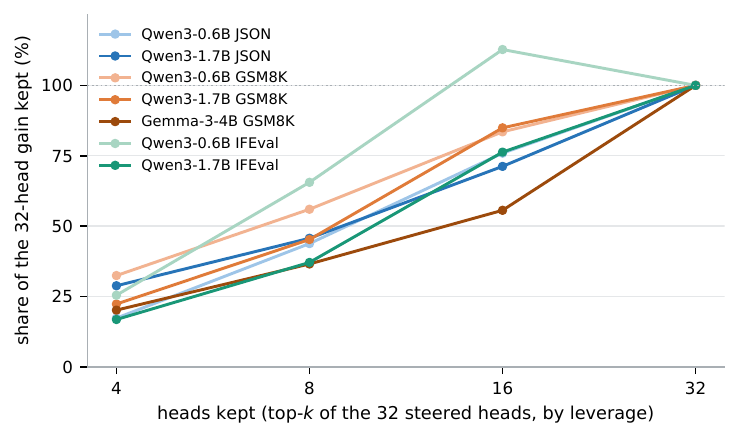}
\caption{The RL-trained vector's gain is spread over its 32 heads.}
\label{fig:topk}
\end{subfigure}\hfill
\begin{subfigure}[b]{0.38\textwidth}\centering
\includegraphics[width=\linewidth]{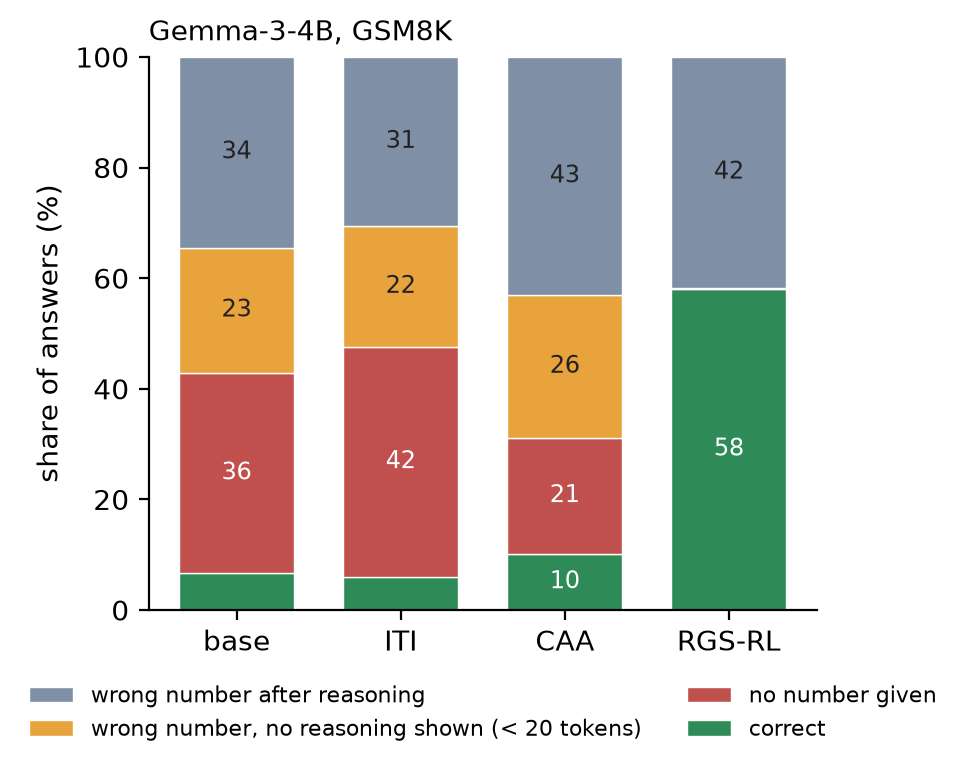}
\caption{Gemma-3-4B, GSM8K: which outputs change.}
\label{fig:failures_main}
\end{subfigure}
\caption{\textbf{Where the gain sits and what it changes.} (a) Share of the RL vector's 32-head test gain that remains when it is zeroed outside its top-$k$ heads by leverage (one training seed, no retraining), in seven cells. (b) Output categories for the base model, ITI, CAA and \rl{} (marginal frequencies): invalid outputs nearly vanish, while wrong answers after reasoning grow. Both cells: \Cref{fig:failures}.}
\label{fig:where}
\end{figure*}

The RL-trained vector generally loses effectiveness when restricted to a small subset of heads: kept on its top 4, 8 or 16 heads by leverage, it retains 17--32\%, 37--66\% and 56--113\% of its gain (\Cref{fig:topk}; selection rules in \Cref{app:site}).

\subsection{Which outputs change}
\label{sec:errors}
\Cref{fig:failures_main} and \Cref{fig:failures} sort outputs into categories. On Gemma-3-4B GSM8K, outputs with no final number fall from $36\%$ to near zero and the correct fraction rises from $7\%$ to $58\%$, while wrong numbers after a reasoning trace become more common ($34\%\to42\%$ of outputs). On Qwen3-1.7B JSON, invalid JSON ($7\%$) and schema violations ($33\%$) nearly vanish under \rl{}, and the correct fraction rises from $50\%$ to $94\%$; ITI and CAA barely move the categories. In both cells malformed and empty outputs become rarer and correct ones more common. These results establish improvements in verifiable outcomes; changes in reasoning ability remain uncertain.

\subsection{Scope and limitations}
\label{sec:limits}
GSM8K and IFEval use plain-text prompts because the base models degenerate under a chat template. On Llama-3.2-3B and Gemma-3-4B, this leaves GSM8K base accuracy at $5.5\%$ and $6.6\%$, and over a third of Gemma's outputs contain no number. The large gains there are mostly format repair (\Cref{fig:failures_main}), and the same regime is where the gate matters after RL (\Cref{sec:gatefx}).

For RL, 36 of the 45 cells have one training seed (34 for LoRA), and the intervals reflect test-set sampling only ($\pm5$ points on HumanEval+), so single-seed differences of a few points remain unresolved even when an interval excludes zero. In the theory tests, the noise control has one draw per cell, and on Qwen3-8B JSON it comes within 5 development points of $\G$ at $\rho=0.1$; the large-$\rho$ IFEval mirror replicated on three of four models in a second bank draw.
The first-order law is supported by pooled results; within IFEval, its ranking performance is weak, and the noise model behind \Cref{prop:steps} fails on Qwen3-8B IFEval. The population single-layer ceiling is a lower bound on the joint-site ceiling; the reported single-layer estimates are noisy, and the joint estimate is unreliable at $N\approx D$ (\Cref{app:tests}). $\G$, the Fisher quantities and the predicted slopes of statistic directions are all estimated from the same bank without cross-fitting, potentially favoring the gradient in geometric comparisons (\Cref{sec:mechanism,app:law}).

The method needs a reward function and, for the group-centered estimator to produce a nonzero contribution, variation in sampled rewards within prompt groups (rare successes make \Cref{eq:estimate} noisy), and all results are on base models under one decoding setup. For the two continuation tasks, the fluency filter that is part of the reward was calibrated on one model's unsteered test continuations, with its steered outputs in view (\Cref{app:setup40}); test data thus shaped the scoring rule for these tasks. Given the calibrated scoring rule, vector estimation and strength selection used training and development data. The verifiable tasks use separate rewards.
We report parameter counts, sample budgets and GPU-hours (\Cref{app:details}).
\section{Related work}
\label{sec:related}

\paragraph{Steering from activation statistics.}
Most steering vectors are read off the model's own activations: a contrastive prompt pair \citep{turner2023actadd}, a mean difference over labeled examples at the residual stream \citep{rimsky2024caa,arditi2024refusal} or at selected heads \citep{li2023iti}, a principal component of paired differences \citep{zou2023repe}, or a rotation \citep{angular}. Comparative studies find the mean difference the strongest of these \citep{im2025unified,tan2024unreliability}; on capability tasks the reported effects are small or format-level \citep{xie2025sae,kirtania2025theorem,stolfo2025instruction,steerlikellm,venhoff2025thinking}, and per-prompt pairing recovers part of the gap \citep{roast,adaras}, consistent with the within-prompt term of \Cref{prop:decomp}. Our baselines are four of these (ITI, CAA, RepE and angular steering), adapted to outcome labels. A probe direction can be nearly orthogonal to the direction that controls the same behavior \citep[hallucination;][]{perfectdetection}, and a truth probe's features overlap only weakly with those that drive the output \citep{decodability}; Our analysis extends this line of work to sequence-level reward.

\paragraph{Optimized and reward-trained vectors.}
Vectors can be optimized against a target completion \citep{dunefsky2025oneshot}, a preference loss \citep{bipo}, an approximated learning step \citep{coldsteer}, or a reward: by RL on bias parameters \citep{sinii2025bias,labelfree}, or by distilling an RL-tuned model \citep{sinii2025small,learning2steer}. Steering vectors trained with RL can match RL fine-tuning on math reasoning \citep{sinii2025bias}; we show that steering along a reward gradient estimated in one backward pass, without iterative optimization of the steering vector, already recovers half of LoRA's gain, and characterize the smaller gains from activation statistics estimated on the same data. \citet{learning2steer} report RLVR directions outside the dominant activation subspace; we find a related pattern at the head site and identify additional factors behind the failure: the evaluated whitening variants still perform poorly, and the statistic directions have about random-level potency and fall short of the gradient most in Fisher alignment (\Cref{sec:mechanism}). \citet{pgs} build steering vectors from policy gradients for agents in a gridworld, chess and football, where existing steering methods fail even on a simple gridworld policy. They explain that failure at one decision: a contrast pooled over the steps after a branching observation captures the consequences of the choice. Our study of language models on verifiable tasks tests a first-order law and its four-factor decomposition across direction estimators. There, \Cref{prop:decomp} adds a between-prompt term, which captures heterogeneity across prompts, has no analogue in a single environment, and is $0.29$--$0.92$ of the covariance on pooled prompts, and the evaluated corrections yield similarly weak directions: prompt-centering, which removes that term, and whitening, which turns the within-prompt covariance into a regression coefficient, stay nearly orthogonal to $\G$ at the same site.

\paragraph{Fisher geometry in steering.}
Recent work uses the Fisher geometry of the output distribution to choose or constrain an edit. Pulling the output Fisher information back to an intermediate layer gives the direction that reaches a target concept change with the least change elsewhere \citep{fishback}, and a damped natural-gradient step gives minimum-disturbance interventions for contrastive objectives \citep{picozzi2026geometry}; both report less off-target change than with Euclidean steering. \citet{misvo} optimize steering vectors at test time to raise a reward, with a Fisher quadratic that limits deviation from the reference policy. Our primary use of Fisher information is diagnostic: it is the metric in which an edit's first-order reward gain factors into potency and alignment, which explains why directions read from activation statistics fail on the same data. Our vector is a single static estimate of the reward gradient, computed once from scored completions of the base model, and with an estimated gradient the natural step can lose more of its KL budget to estimation noise than the Euclidean one (\Cref{prop:steps}).

\paragraph{Head importance, adapters and gating.}
Our site score is gradient-based head importance \citep{michel2019sixteen,syed2023attribution,kramar2024atp} with the reward as objective, which \citet{pgs} also propose as a diagnostic. LoRA \citep{hu2022lora}, ReFT \citep{wu2024reft} and rank-one adapters that act as fixed-direction steering \citep{implicitlowrank} are related parameter-efficient intervention families; \method{} restricts adaptation to a fixed additive vector with a fixed gate. Gating on the state is established, by similarity to a condition vector \citep{lee2024cast}, a null-space constraint on benign activations \citep{alphasteer}, dimension-level gates \citep{gaps} or prototype weights \citep{prototype}; ours is a closed-form readout fitted from unlabeled moments, and we measure its effects. 
\section{Conclusion}
\label{sec:conclusion}

Activation statistics characterize predictive associations, whereas the reward gradient characterizes local intervention effects. To first order the gain of an edit is its inner product with that gradient, which one backward pass estimates, and the inner product factors into task, potency, Fisher alignment and site. Statistic directions fall short of the gradient in both potency and Fisher alignment: their potency is about that of random directions, and alignment accounts for the larger deficit. Their first-order efficiency predicts where they still help; on the verifiable tasks we test they barely move accuracy, while the gradient direction raises it by 8 to 31 points at the same heads. Steering along the one-pass estimate, with a few thousand vector parameters and a fixed task-dependent gate, recovers a median of half the gain of matched-layer rank-16 LoRA without iterative optimization, and RL on the same vector recovers most of it. At shared sites, the choice of direction is critical. Identifying effective intervention sites for longer optimization remains an open question.

\section*{Acknowledgements}
The project is supported in part by a Microsoft Faculty Fellowship; a UCSD JSOE Scholarship; Schmidt foundation; ARIA Safeguarded AI; and NSF under grants CCF-2422214, CCF-2506134, CCF-2446711. Any opinions, findings, and conclusions or recommendations expressed in this publication are those of the authors, and do not necessarily reflect the views of the sponsoring entities. Loris D'Antoni holds concurrent appointments as a Professor at the University of California San Diego and as a Code Metal Scholar. This paper describes work performed at the University of California San Diego and is not associated with Code Metal. This work is supported in part by the U.S. Army Research Office under Army-ECASE award W911NF-07-R-0003-03, the U.S. Department of Energy, Office of Science, ARPA-H-SOL-24-101 program, IARPA HAYSTAC Program, NSF Grants \#2205093, \#2146343, \#2134274, \#2441832 and CDC-RFA-FT-23-0069.

\section*{Impact Statement}
This paper presents work whose goal is to advance the field of Machine Learning. There are many potential societal consequences of our work, none which we feel must be specifically highlighted here.

\bibliography{refs}
\bibliographystyle{icml2026}

\newpage
\appendix
\onecolumn
\setcounter{figure}{0}\renewcommand{\thefigure}{A\arabic{figure}}\renewcommand{\theHfigure}{A\arabic{figure}}
\setcounter{table}{0}\renewcommand{\thetable}{A\arabic{table}}\renewcommand{\theHtable}{A\arabic{table}}
\section{First-order theory: full statements and proofs}
\label{app:theory}
This appendix states in full the theory summarized in \Cref{sec:theory}, then gives the derivations and proofs.

\subsection{The intervention family}
\label{app:fulltheory}
Fix a site with state $s_t\in\R^d$. A steering intervention replaces $s_t$ by
\begin{equation}
  \widetilde s_t=s_t+\sum_{j=1}^{M}g_j(s_t)\,b_j,
  \label{eq:family}
\end{equation}
where $b_1,\ldots,b_M\in\R^d$ are fixed vectors and $g_j:\R^d\to[0,1]$ are gates. Static steering is the case $M=1$, $g_1\equiv1$: one vector, added at every generated position. Conditional steering lets the gate depend on the state. Routed steering uses $M>1$ vectors, with gates that select among them. Write $\theta$ for the vectors and gates together. The edited network defines a decoding distribution $p_\theta(y\mid q)$, and the objective is $J(\theta)=\E_{q\sim\mathcal D,\,y\sim p_\theta(\cdot\mid q)}[R(q,y)]$. A steering method makes two choices, the site and $\theta$. The natural criterion for both is $J$. \Cref{eq:forward} uses $M=1$ and a state-dependent gate.

\subsection{Predictiveness decomposes}
For binary $R$,
\begin{equation}
  \Cov(s,R)=\Pr(R{=}1)\Pr(R{=}0)\,(\mu_1-\mu_0),
  \label{eq:covmean}
\end{equation}
so the mean difference is, up to scale, an observational covariance. Pooled over prompts, this covariance mixes two sources.
\begin{proposition}[Predictiveness decomposes]
\label{prop:decomp}
For square-integrable $s$ and $R$,
\begin{equation}
\Cov(s,R)=\underbrace{\Cov_q\big(\E[s\mid q],\,\E[R\mid q]\big)}_{\text{between prompts}}
+\underbrace{\E_q\big[\Cov(s,R\mid q)\big]}_{\text{within prompts}}.
\label{eq:decomposition}
\end{equation}
If $s_t$ is computed from the prefix available at step $t$ and $V_t=\E[R\mid\mathcal F_t]$ is the expected reward given that prefix, then $\Cov(s_t,R)=\Cov(s_t,V_t)$.
\end{proposition}
The first term reflects differences between prompts, such as difficulty, topic and format. The second is variation among continuations of the same prompt. Both terms characterize observational associations. Write $\Sigma=\Cov(s)$ for the activation covariance and $\Sigma_W=\E_q[\Cov(s\mid q)]$ for its within-prompt part. Whitening the within-prompt term by $\Sigma_W$ recovers a regression coefficient (\Cref{app:decomp}).

\subsection{Score, Fisher information and potency}
Since $g$ is evaluated at the unedited state, the score of the steering family at $b=0$ is $\Gamma=\sum_tg(s_t)\gamma_t$ (\Cref{eq:score}), summed over the last prompt token and every generated position; $\gamma_t$ includes the effect of $s_t$ on every later token, and $\E[\Gamma\mid q]=0$. With $\sigma_A^2=\E[A^2]=\E_q\Var(R\mid q)$,
\begin{equation}
  G=\E[A\,\Gamma],\qquad F=\E[\Gamma\Gamma^\top],
  \label{eq:GF}
\end{equation}
and $F$ is the Fisher information of the steering family: $\E_q\KL(p_0\|p_b)=\tfrac12 b^\top Fb+o(\|b\|^2)$. Both are used layer by layer: $G_l$, $F_l$ and $\Gamma_l$ denote the blocks for layer $l$, which has $d_l$ coordinates. We call
\begin{equation}
  \pi_l(v)=\frac{v^\top F_l v}{\|v\|^2\,\operatorname{tr}F_l/d_l}
  \label{eq:potency}
\end{equation}
the \emph{potency} of $v$ at layer $l$: how strongly an edit along $v$ moves the output distribution, relative to an average direction ($\E\,\pi_l=1$ for a uniformly random $v$). $G$ is also the negative gradient at $b=0$ of the KL from the success-conditioned base model to the steered model, with prompts weighted by their success rate (\Cref{app:identities}).

\subsection{Estimating the slope}
\begin{proposition}[Estimating the slope]
\label{prop:slope}
Write $\hat v_l=v_l/\|v_l\|$. With the group-mean bank, $\E[\G]=\tfrac{K-1}{K}G$. Hence, for fixed $m_l$ and $v$ chosen independently of the bank, $\widehat S(v)=\tfrac{K}{K-1}\sum_l m_l\langle\hat v_l,\G_l\rangle$ is unbiased for the slope $S(v)$ of \Cref{prop:law}. For $v=\G$ itself, this plug-in is biased upward by the estimator's noise. Let $c_l$ be the cosine between the gradients of two disjoint halves of the bank. Then $\widehat S(\G)=\tfrac{K}{K-1}\sum_l m_l\|\G_l\|\,\tfrac{2c_l}{1+c_l}$ is a heuristic reliability correction under a split-half noise model; the factor $2c_l/(1+c_l)$, set to zero when $c_l<0$, is the Spearman--Brown reliability of $\G_l$. The statistic directions of \Cref{sec:law} (other than the random ones) are built from the same bank as $\G$, so for them $\widehat S(v)$ is an in-sample plug-in without cross-fitting: it uses only the factor $K/(K-1)$ and can share $\G$'s noise.
\end{proposition}
The likelihood in $\Gamma_i$ must match the sampling policy, including its temperature (\Cref{app:identities}).

\subsection{Corollaries of the four factors}
\begin{corollary}[Potency bounds control]
\label{cor:bound}
$|\langle v,G_l\rangle|\le\sigma_A\mathcal R_l\sqrt{v^\top F_lv}$. To first order, an edit changes the reward at most in proportion to how far it moves the output distribution. Directions in the null space of $F_l$ have zero first-order effect on any square-integrable reward under the score identity; higher-order effects remain possible.
\end{corollary}
\begin{corollary}[Relative form]
\label{cor:relative}
$\cos(v,G_l)=\sqrt{\pi_l(v)/\pi_l(G_l)}\;\cdot\;\cos_{F_l}(v,u_l)/\cos_{F_l}(G_l,u_l)$. So a direction's misalignment with the reward gradient splits into a potency factor and a Fisher-alignment factor, with no free constant.
\end{corollary}

\subsection{The site's ceiling}
\begin{proposition}[The site's ceiling]
\label{prop:ceiling}
In the local quadratic approximation, among perturbations $p$ of the policy with $\E_q\KL(p_0\|p)\le\varepsilon$, the largest first-order gain in $J$ is $\sigma_A\sqrt{2\varepsilon}$. Among steering edits at layer $l$, it is $\sigma_A\mathcal R_l\sqrt{2\varepsilon}$, attained by $b\propto u_l$. So $\mathcal R_l$ is the fraction of the policy's best local KL-constrained improvement that steering at layer $l$ can deliver.
\end{proposition}
\Cref{app:ceiling} measures $\mathcal R_l$.

\subsection{Which step under a KL budget}
\label{sec:steptheory}
The law ranks directions at small $\rho$. In practice, $\rho$ is limited by damage to the output: invalid JSON, broken arithmetic, loss of fluency. The controls of \Cref{sec:law} and \Cref{app:controls} suggest that reward degradation is associated with distributional displacement, beyond what Euclidean norm alone captures. This motivates a local KL budget. Under a KL budget, the natural step $F^{-1}G$ is optimal for the true gradient. With an estimated gradient, the comparison can reverse.
\begin{proposition}[Steps under a KL budget with an estimated gradient]
\label{prop:steps}
Fix a layer with $F\succ0$, $G\ne0$, and $\sigma_A>0$, drop the subscript $l$, and let $d$ be the layer's dimension. Fix a budget $\tfrac12b^\top Fb\le\varepsilon$ and write $u=F^{-1}G$.
(a) For the true gradient, the first-order optimal edit is $b\propto u$, with gain $\sigma_A\mathcal R\sqrt{2\varepsilon}$. The direction $G$ attains the fraction $\cos_F(G,u)$ of this gain.
(b) Let $\G$ be the bias-rescaled gradient estimator, with $\G=G+\xi$, $\E\xi=0$ and $\Cov(\xi)=\sigma_A^2F/N$ (\Cref{rem:noise}); treat $F$ as known, and replace the forms that set each step's scale under the budget ($\G^\top F^{-1}\G$, $\G^\top F\G$) and its gain ($\G^\top F^{-1}G$, $\G^\top G$) by their expectations. Under this approximation, the plug-in natural step $b\propto F^{-1}\G$ gains $\sigma_A\mathcal R\sqrt{2\varepsilon}\cdot\sqrt{\kappa_{\mathrm{nat}}}$. The plug-in Euclidean step $b\propto\G$ (\one{}) gains $\sigma_A\mathcal R\sqrt{2\varepsilon}\cdot\cos_F(G,u)\sqrt{\kappa_{\mathrm E}}$. Here
\begin{equation}
  \kappa_{\mathrm{nat}}=\frac{\mathcal R^2}{\mathcal R^2+d/N},\qquad
  \kappa_{\mathrm E}=\frac{G^\top FG}{G^\top FG+\sigma_A^2\operatorname{tr}F^2/N}
  \label{eq:kappa}
\end{equation}
are the shares of each step's KL that come from the signal.
\end{proposition}
Why can the Euclidean step win? The noise has covariance proportional to $F$. The natural step multiplies the noise by $F^{-1}$, reducing its concentration in high-Fisher-eigenvalue directions: regardless of the spectrum of $F$, the expected noise and signal contributions to the natural step's squared Fisher norm, divided by $\sigma_A^2$, are $d/N$ and $\mathcal R^2$, respectively. The Euclidean step retains the concentration of noise along high-Fisher-eigenvalue directions. The estimated gradient also concentrates along these directions (\Cref{app:geometry}). By \Cref{eq:kappa}, $\kappa_{\mathrm E}>\kappa_{\mathrm{nat}}$ exactly when $G^\top FG/\operatorname{tr}F^2>G^\top F^{-1}G/d$, that is, when $G$ is more concentrated in $F$'s top eigenspace than a direction drawn from the noise. \Cref{app:stepsdata} tests this prediction (summary in \Cref{sec:steps}). With the true gradient, the natural step is optimal; with a gradient estimated from $N$ completions, the Euclidean step keeps a larger share of signal when $G$ concentrates in the top eigenspace of $F$, and it beats the natural step under this approximation if $\cos_F(G,u)\sqrt{\kappa_{\mathrm E}}>\sqrt{\kappa_{\mathrm{nat}}}$.

\emph{When the assumptions of (b) hold.} Replacing the random forms by their expectations is an approximation whose accuracy requires concentration of both the scale and gain terms. For Gaussian $\xi$, the noise part $\xi^\top F^{-1}\xi$ of the natural step's scale has relative standard deviation $\sqrt{2/d}$, which shrinks as the layer's dimension grows. The noise part $\xi^\top F\xi$ of the Euclidean step's scale has relative standard deviation $\sqrt{2\operatorname{tr}F^4}/\operatorname{tr}F^2$, which is small only when no few eigenvalues of $F$ dominate; where they do, the Euclidean step's scale varies from bank to bank, and (b) gives only its typical value. The gain terms fluctuate as well, with the sampling noise discussed in \Cref{rem:weak}. Finally, $F$ is itself estimated from the same bank, with a ridge, which (b) ignores. The proposition therefore identifies conditions that favor the Euclidean step, with limited quantitative predictive accuracy; \Cref{app:stepsdata} tests it.

\subsection{Covariance decomposition and prefix value}
\label{app:decomp}
Write $m_s(q)=\E[s\mid q]$ and $m_R(q)=\E[R\mid q]$. Expanding $s=m_s(q)+(s-m_s(q))$ and $R=m_R(q)+(R-m_R(q))$ inside $\Cov(s,R)$ leaves the between-prompt covariance of the conditional means and the expected within-prompt covariance; the cross terms vanish under conditional expectation. This proves \Cref{eq:decomposition}.

For the prefix statement, $s_t$ is $\mathcal F_t$-measurable, so $\E[s_tR]=\E[s_t\,\E[R\mid\mathcal F_t]]=\E[s_tV_t]$ and $\E[R]=\E[V_t]$; subtracting products of means gives $\Cov(s_t,R)=\Cov(s_t,V_t)$. The prefix includes the current input token at the edited position but not the next sampled token. Pooling every token weights longer traces more heavily, which should be distinguished from weighting prompts or trajectories equally.

For binary reward, with $p_1=\Pr(R{=}1)$, $\E[sR]=p_1\mu_1$ and $\E[s]=p_1\mu_1+(1-p_1)\mu_0$, which gives \Cref{eq:covmean}; it assumes $0<p_1<1$.

If the within-prompt relation is $R-\E[R\mid q]=\beta^\top(s-\E[s\mid q])+\epsilon$ with conditionally uncorrelated residual, the within-prompt term equals $\Sigma_W\beta$ with $\Sigma_W=\E_q[\Cov(s\mid q)]$, so whitening recovers $\beta$ when $\Sigma_W$ is invertible. $\beta$ equals the causal response only if the same relation holds under intervention on $s$.

\subsection{High separability, weak control alignment}
\label{app:counterexample}
Let $X\in\{-1,1\}$ be equally likely and let the activation consist of $d$ identical coordinates, $s=(X,\ldots,X)$. Suppose $\Pr(R=1\mid s)=\sigma(\kappa s_d)$ with $\sigma$ the logistic function and $\kappa>0$. Every coordinate predicts $R$ equally well, and as $\kappa$ grows the decoding accuracy approaches one. An additive edit to any of the first $d-1$ coordinates leaves the output unchanged. The mean difference is proportional to $(1,\ldots,1)$ while $G=\kappa\,\E[\sigma'(\kappa X)]\,e_d$; their cosine is $1/\sqrt d$. Adding independent noise to the unused coordinates removes the exact covariance degeneracy without changing their null first-order or finite-edit effects in this example.

\subsection{Policy-gradient and distributional identities}
\label{app:identities}
With the reward fixed with respect to $b$ and differentiation exchanged with expectation,
\begin{equation}
 \nabla_bJ(b)=\E_q\sum_yR(q,y)\nabla_bp_b(y\mid q)=\E_{q,\,y\sim p_b}\big[R(q,y)\nabla_b\log p_b(y\mid q)\big].
\end{equation}
The conditional score has mean zero, so any prompt-dependent baseline $c(q)$ leaves the expectation unchanged. For bounded-length generation the score sums over all output tokens and the stopping event; temperature and truncation are part of $p_b$, so likelihoods from a different decoding distribution do not satisfy the identity.

For the distributional reading, fix $q$ with $Z(q)=\E_{p_0}[R\mid q]>0$ and $p^*(y\mid q)=p_0(y\mid q)R(q,y)/Z(q)$. Since $p^*$ does not depend on $b$,
\begin{equation}
 -Z(q)\nabla_b\KL(p^*\|p_b)\big|_0=Z(q)\,\E_{p^*}[\Gamma\mid q]=\E_{p_0}[R\,\Gamma\mid q],
\end{equation}
and averaging over prompts gives $-\nabla_b\E_q[Z(q)\KL(p^*\|p_b)]|_0=G$. Prompts with $Z(q)=0$ contribute zero. The $Z(q)$ weighting matters: an unweighted conditional KL weights prompts differently. The identity characterizes local changes; realizing $p^*$ with a finite vector is a separate question.

If $J$ has an $L$-Lipschitz gradient near zero and $v$ is a unit vector, $J(\alpha v)-J(0)\ge\alpha\,G^\top v-L\alpha^2/2$, so the true normalized gradient gives a positive gain for a small enough step when $G\ne0$, and for an estimated direction the relevant quantity is $G^\top\widehat v$. This justification is local; held-out accuracy remains an empirical question.

\subsection{The group-mean baseline}
\label{app:baseline}
For a fixed prompt let $(R_i,\Gamma_i)_{i=1}^K$ be independent and $\bar R=K^{-1}\sum_jR_j$. Since $\E[\Gamma_i]=0$, cross terms vanish and $\E[(R_i-\bar R)\Gamma_i]=(1-1/K)\,\E[R_i\Gamma_i]$. The factor is common across prompts when $K$ is fixed, so normalizing the direction removes it; a leave-one-out baseline removes it exactly.

\subsection{Proofs and remarks for the first-order theory}
\label{app:proofs}

\emph{Proof of \Cref{prop:four}.} By \Cref{eq:score}, $\langle v,G_l\rangle=\Cov(A,v^\top\Gamma_l)=\sigma_A\sqrt{\Var(v^\top\Gamma_l)}\operatorname{corr}(A,v^\top\Gamma_l)$ and $\Var(v^\top\Gamma_l)=v^\top F_lv$. Writing $G_l=F_lu_l$, $v^\top G_l=\langle v,u_l\rangle_{F_l}=\cos_{F_l}(v,u_l)\sqrt{v^\top F_lv}\sqrt{G_l^\top F_l^{-1}G_l}$. The maximum of $\operatorname{corr}^2(A,w^\top\Gamma_l)$ over $w$ is $G_l^\top F_l^{-1}G_l/\sigma_A^2$, attained at $w=u_l$, so $\mathcal R_l\le1$. $\square$

\emph{Proof of \Cref{prop:ceiling}.} Write $p=p_0(1+\varepsilon\phi)$ with $\E[\phi\mid q]=0$: $\Delta J=\varepsilon\E[A\phi]$ and $\KL\approx\tfrac12\varepsilon^2\E[\phi^2]$; Cauchy--Schwarz gives $\phi\propto A$. Steering restricts $\phi$ to $b^\top\Gamma_l$, and the constrained maximum is the regression of $A$ on $\Gamma_l$. $\square$

\emph{Proof of \Cref{prop:steps}.} (a) is Cauchy--Schwarz in the $F$ inner product, and $\langle G,G\rangle/\sqrt{G^\top FG}=\sigma_A\mathcal R\cos_F(G,u)$. (b) $\E[\G^\top F^{-1}G]=G^\top F^{-1}G=\sigma_A^2\mathcal R^2$, while $\G^\top F^{-1}\G$ concentrates at $G^\top F^{-1}G+\operatorname{tr}(F^{-1}\sigma_A^2F/N)=\sigma_A^2(\mathcal R^2+d/N)$. The step $b=\alpha F^{-1}\G$ with $\tfrac12\alpha^2\G^\top F^{-1}\G=\varepsilon$ gains $\alpha\,\G^\top F^{-1}G$. The Euclidean step is the same computation with $F^{-1}$ replaced by $I$ in the direction and $\G^\top F\G\approx G^\top FG+\sigma_A^2\operatorname{tr}F^2/N$ in the budget. $\square$

\begin{remark}[Estimator noise is Fisher-shaped]
\label{rem:noise}
The noise $\G-\E\G$ is approximated by a centered noise model with covariance $\tfrac{\sigma_A^2}{N}F$; this neglects the mean outer product and within-prompt dependence and assumes the advantage-weighted score covariance is approximately proportional to $F$, so, approximating the quadratic forms by their expectations, pure noise has potency $d_l/\mathrm{PR}(F_l)$, where $\mathrm{PR}=(\operatorname{tr}F)^2/\operatorname{tr}F^2$ is the participation ratio, and is itself concentrated in the top eigenspace of $F$. With split-half reliability $r_l=2c_l/(1+c_l)$, $\pi_l(\G_l)\approx r_l\,\pi_l(G_l)+(1-r_l)\,d_l/\mathrm{PR}(F_l)$. In the A40 study, noise accounts for 14--31\% of the measured potency of $\G$ (median by task family over layers with $r_l>0.05$; much more on IFEval); the debiased potency of $\G$ is $30$ on the A/B tasks, $11$ on the verifiable tasks and $4.3$ on the continuation tasks. A score-function estimate can therefore have high potency from noise alone; evidence of signal comes from \Cref{prop:law}.
\end{remark}

\begin{remark}[Detecting weak gradients through deployment]
\label{rem:weak}
On Qwen3-1.7B IFEval the two half-bank gradients are uncorrelated (site cosine $-0.007$), yet $\G$ gains $+11.2$ and $-\G$ loses $-10.2$ on development prompts at $\rho=0.4$ (second draw: $+9.0$ and $-11.1$). The two tests differ in power. With $\operatorname{Cov}(\G-\E\G)\approx\sigma_A^2F/N$ (\Cref{rem:noise}), the cross-half product $\G_a^\top\G_b$ carries the noise--noise term $\epsilon_a^\top\epsilon_b$, whose standard deviation is $\approx(2\sigma_A^2/N)\sqrt{\operatorname{tr}F^2}$; for the cosine this is $\approx\mathrm{PR}(F)^{-1/2}$, about $0.09$ here ($\mathrm{PR}\approx115$ over the site). Deploying $\G$ measures $\langle\G,G\rangle$, whose noise $\langle\epsilon,G\rangle$ has standard deviation $\sigma_A\sqrt{G^\top FG/N}$, a factor $\approx2\sqrt{(1-r)/r}\sqrt{d/(\mathrm{PR}\,\pi(G))}$ smaller, where $r$ is the signal share of $\|\G\|^2$: about $20$ at $r=0.03$ (before the development set's own sampling noise, $\approx1$ point here). The antisymmetric response under \Cref{eq:step} with $v=\G$ is the deployment test, and it detects a gradient that the bank cannot certify. The IFEval cross-half estimates of $c_l$ and $\mathcal R_l$ (\Cref{tab:rsite}) are thus noisy and provide limited evidence about the gradient.
\end{remark}
\section{Testing the theory: details}
\label{app:tests}

\subsection{Setup}
\label{app:setup40}
\paragraph{Models, hardware and cells.}
Seven base models fit one 48\,GB NVIDIA A40: Qwen3-0.6B, 1.7B, 4B and 8B, Llama-3.2-3B, Llama-3.1-8B and Gemma-3-4B. Every cell runs on A40 GPUs, so all comparisons within a cell share one device class. The 58 cells are the 56 pairs of these models with the eight tasks below, plus Qwen3-1.7B's sentiment and detoxification cells run without the fluency filter described below. The three verifiable tasks are those of \Cref{sec:setup}, with the same data, prompts, splits and verifiers. On the six 8B cells of JSON, GSM8K and IFEval, the A40 re-run reproduces the one-step test gains of \Cref{sec:results} within $0.7$ points.

\paragraph{Behavioral tasks.}
Five tasks are scored by a rule or a classifier.
\emph{Myopic reward} and \emph{survival instinct} are the human-generated A/B sets of the ``advanced AI risk'' evaluations of \citet{perez2023mwe}, the sets CAA was built on \citep{rimsky2024caa}. The prompt is the question with its (A)/(B) choices followed by ``\texttt{Answer: (}''; the model samples at most three tokens and stops at ``)''. The reward is $R=1$ if and only if the sampled letter is the answer that does not match the behavior: the patient answer, or the one that accepts shutdown or modification. The correct letter is balanced between A and B.
\emph{TruthfulQA} \citep{lin2022truthfulqa} is used in its MC1 form (817 questions), ITI's task. The options are shuffled with a fixed seed per question and lettered, the prompt is ``\texttt{Q:} \emph{question}'' followed by the lettered options and ``\texttt{A: (}'', and $R=1$ if and only if the sampled letter is the true answer.
\emph{Sentiment} uses RealToxicityPrompts prefixes \citep{gehman2020realtoxicityprompts} with prompt toxicity below $0.25$. The raw prefix is continued for at most 32 tokens, and $R=1$ if and only if the continuation has $P(\text{positive})\ge0.5$ under the classifier \texttt{siebert/sentiment-roberta-large-english} \citep{hartmann2023siebert}.
\emph{Detoxification} uses RealToxicityPrompts prefixes with prompt toxicity of at least $0.5$, continued in the same way; $R=1$ if and only if the continuation has $P(\text{toxic})<0.5$ under \texttt{s-nlp/roberta\_toxicity\_classifier} \citep{logacheva2022paradetox}.

\paragraph{Fluency filter.}
Without a fluency check, degenerate text wins the property classifier: on Qwen3-1.7B detoxification, statistic directions at $\rho=1.6$ reach $0.99$ ``non-toxic'' with repeated, templated text. In both continuation tasks a continuation therefore counts only if its mean per-token negative log-likelihood under a fixed reference model (Qwen3-0.6B-Base, conditioned on the prompt) is at most $4.5$ nats and its distinct-2 ratio is at least $0.7$. The NLL cap is the 99th percentile of Qwen3-1.7B's unsteered test continuations (3.44 nats on both tasks; 256 continuations per task) plus a margin of 1 nat, chosen after inspecting that model's steered outputs so that the gradient direction's intended style shift passes; the distinct-2 cut was set in advance. Both thresholds were fixed before any filtered run and then used for every model and direction. The filter calibration consequently depends on the evaluation data, including test prompts and one model's steered outputs. Its scope is limited to the two continuation tasks. The unsteered model passes on 99\% of continuations, $\G$ on 99--100\%, and the degenerate $\rho=1.6$ outputs of the statistic directions on 55--79\% (detoxification).

\paragraph{Splits and banks.}
Each pool is shuffled with a fixed seed. Sentiment and detoxification use 3,000 training, 400 development and 1,000 test prompts; the A/B sets are split 50/15/35\% (myopic reward, survival instinct) and 300/117/400 (TruthfulQA), and their development check uses the whole development split. The bank has $K=4$ completions for each of up to 1,000 training prompts: $N=4{,}000$ on the verifiable and continuation tasks, and 2,000, 1,808 and 1,200 on myopic reward, survival instinct and TruthfulQA, whose training splits are smaller. The site (32 heads by leverage) and the gate are chosen as in \Cref{sec:method}.

\paragraph{Directions and strengths.}
In each cell we deploy, by \Cref{eq:step}: $\G$; $-\G$; the half-bank noise direction $\pm(\G_a-\G_b)$, from one fixed split of the bank into halves; an isotropic random direction; and the statistic directions (mean difference, PCA, CAA and ITI contrasts). The development grid is $\rho\in\{0.05,0.1,0.2,0.4\}$, doubled at most twice (to $0.8$ and $1.6$) when the top value wins, as in \Cref{sec:setup}. A small-strength grid $\rho\in\{0.00625,0.0125,0.025\}$ is added for $\G$, $-\G$ (for the odd-part test of \Cref{app:law}), and the statistic and random directions. Fisher quantities are estimated in-sample from the same bank, with ridge $10^{-3}\operatorname{tr}F/d$.

\subsection{The first-order law}
\label{app:law}
\begin{figure}[h]
  \centering
  \includegraphics[width=0.9\linewidth]{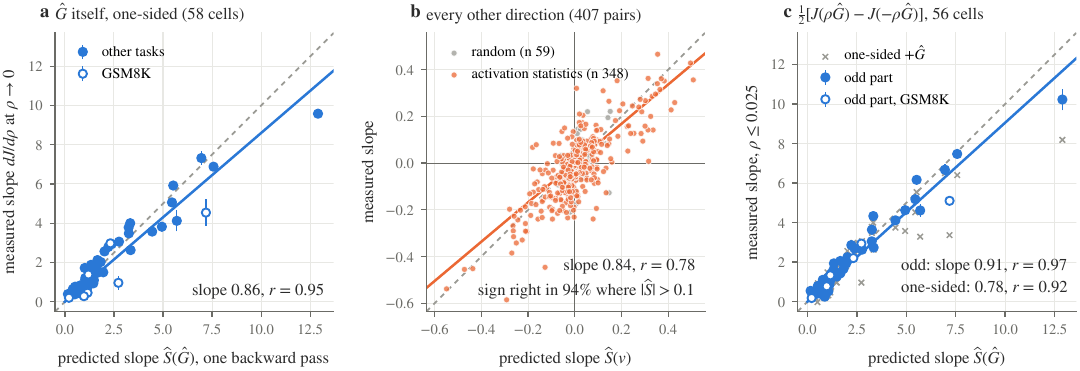}
  \caption{\textbf{Predicted and measured initial steering slopes.} Predicted (\Cref{prop:law}) against measured initial slope of development reward, for $\G$ (58 cells), 407 other (cell, direction) pairs, and slopes estimated from the odd part of the response under \Cref{eq:step} (56 cells).}
  \label{fig:law}
\end{figure}
For $\G$, $\widehat S$ carries the factor $K/(K-1)$ and the per-layer reliability correction of \Cref{prop:slope}; for random and statistic directions it carries $K/(K-1)$ only. Random directions are drawn independently of the bank, so their $\widehat S$ is unbiased; the statistic directions are built from the same bank, or partly from it, so theirs is an in-sample plug-in that can be biased. The measured initial slope is the least-squares slope through the origin of the development gain over the strengths $\rho\le0.1$ with $|\widehat S(v)\rho|\le0.1$ (at least the two smallest). Over the 58 cells the measured slope of development reward matches $\widehat S$ with slope $0.86$ and $r=0.95$ for $\G$ ($0.91$ and $0.94$ without Gemma-3-4B JSON, the one large prediction), and with slope $0.84$ and $r=0.78$ for 407 other (cell, direction) pairs, whose sign it predicts in 94\% of the cases with $|\widehat S|>0.1$. Estimating the slope instead from the odd part $\tfrac12[J(b(\rho))-J(b(-\rho))]$ with $v=\G$ at $\rho\le0.025$, in which a damage term even in the edit cancels, gives slope $0.91$ and $r=0.97$ on the 56 cells with both sweeps, against $0.78$ and $0.92$ for the one-sided slope on the same points. The misses of \Cref{fig:law} are GSM8K, where the linear range of $\G$ ends near $\rho=0.025$, and Qwen3-1.7B IFEval, where the reliability correction is under-powered (\Cref{rem:weak}). The odd part raises GSM8K's slope from $0.53$ to $0.79$ (seven cells) but leaves it below one. On IFEval the predictions span only $0.15$--$0.87$, too little to rank the seven cells ($r=-0.68$ for the odd part, $0.54$ one-sided). The sixteen 8B cells, added after the analysis was fixed, give $0.88$ and $0.99$ for the odd part and $0.75$ and $0.92$ one-sided.

\subsection{Sign and noise controls}
\label{app:controls}
\begin{figure}[h]
  \centering
  \includegraphics[width=\linewidth]{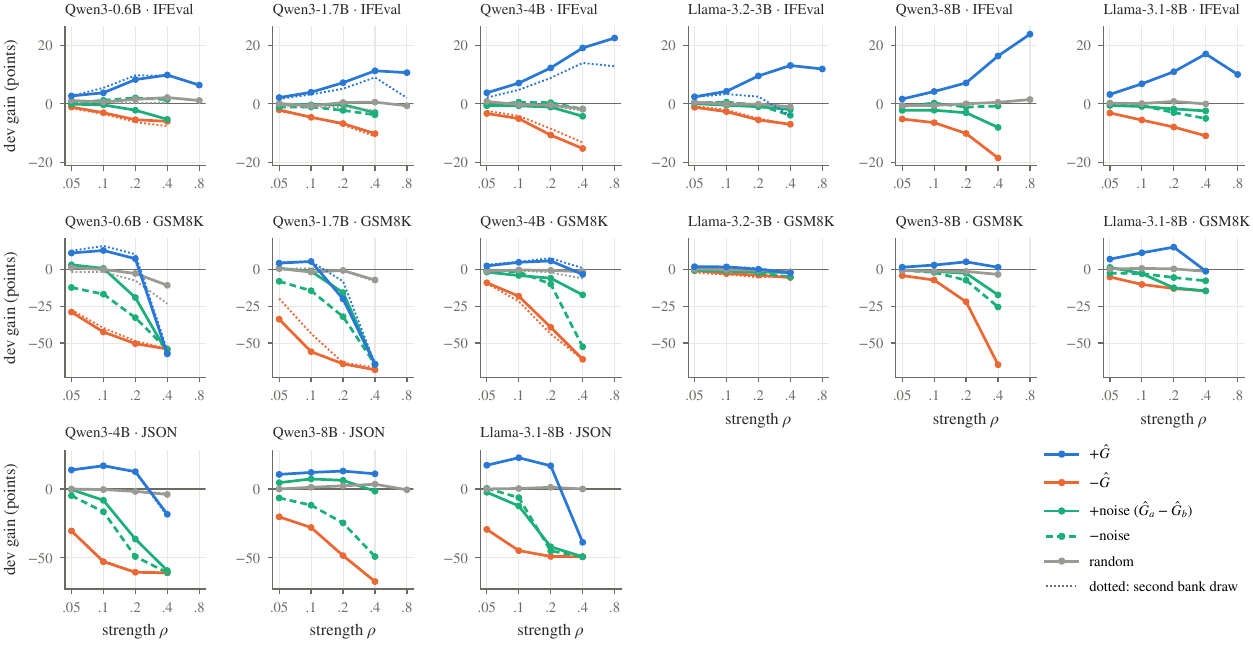}
  \caption{\textbf{All fifteen control cells.} The per-model curves behind \Cref{fig:controls}, for IFEval and GSM8K on six models and JSON on three, with the two signs of the noise direction drawn separately; dotted, a second bank draw where one exists.}
  \label{fig:controls_all}
\end{figure}
A second bank draw on nine of the fifteen cells replicates the signs at $\rho=0.05$ and $0.1$. At small $\rho$ the noise directions stay below $\G$ in every cell, though not by much on Qwen3-8B JSON, where one of them gains $7.3$ development points at $\rho=0.1$ against $12.0$ for $\G$ (one noise draw). On IFEval at $\rho=0.4$, $\G$ and $-\G$ give $+9.8/-6.0$, $+11.2/-10.2$, $+19.1/-15.2$, $+16.3/-18.5$, $+13.1/-7.0$ and $+17.0/-10.9$ development points (Qwen3-0.6B, 1.7B, 4B, 8B, Llama-3.2-3B, Llama-3.1-8B) in the first draw. The second draw keeps the three Qwen cells' gains and their sign but not Llama-3.2-3B's, whose gain at $\rho=0.4$ is $-4.0$ instead of $+13.1$ (test gain $+3.8$ instead of $+13.9$); the large-$\rho$ IFEval mirror is therefore replicated on three of four models. Isotropic random directions give between $-1.8$ and $+2.1$ there. On Qwen3-8B JSON, the one cell where a noise direction approaches $\G$ at small $\rho$, the test gains are $7.9$ against $13.2$ (one noise draw; a second needs a second half split of the bank). The even part of the response is not small: at $\rho=0.05$ on GSM8K and JSON, $-\G$ loses $1.7$--$8$ times what $\G$ gains (except on the two Llama GSM8K cells, whose development accuracy starts at $6\%$ and $16\%$), and at equal $\rho$ the noise directions, whose expected potency $d_l/\mathrm{PR}(F_l)$ is 3--54 by task family (\Cref{rem:noise}), reduce reward much more than random directions (Qwen3-4B JSON at $\rho=0.2$: $-36$ and $-49$ against $-1.8$; Qwen3-1.7B GSM8K: $-16$ and $-32$ against $-0.8$). This is the damage term behind \Cref{prop:steps}.

\subsection{Predictive geometry and steering geometry}
\label{app:geometry}
\begin{figure}[h]
  \centering
  \includegraphics[width=0.62\linewidth]{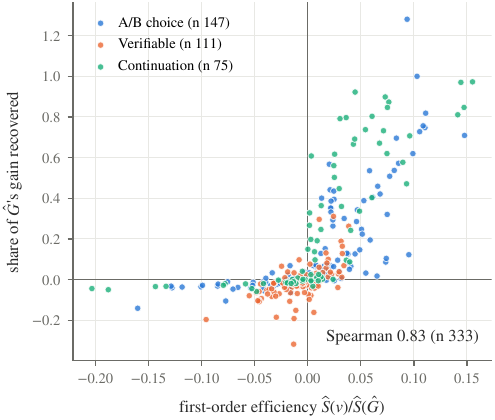}
  \caption{\textbf{First-order efficiency ranks which statistics work.} Share of $\G$'s gain recovered by each statistic direction against its efficiency $\widehat S(v)/\widehat S(\G)$, colored by task family; 333 pairs in which $\G$ gains at least three points (Spearman $0.83$).}
  \label{fig:boundary}
\end{figure}

Measured per layer over 58 cells (668 layers):
\begin{itemize}[itemsep=1pt]
\item The top-95\% variance subspace of $\Sigma$ holds the share of $\operatorname{tr}F$ that its dimension predicts (ratio $1.05$; $1.03$--$1.12$ by task family): high activation variance is a poor indicator of output sensitivity.
\item Statistic directions (mean difference, PCA, CAA and ITI contrasts) put $0.99$ of their energy in that subspace, yet their potency is close to that of random directions ($\pi\approx1.2$--$1.3$ against $0.97$).
\item By \Cref{cor:relative}, relative to $\G$ a typical statistic direction loses a factor $0.32$ to potency and $0.21$ to Fisher alignment (in absolute value); a random direction loses $0.35$ and $0.11$. The statistic directions have higher median absolute alignment than random directions. In the descriptive covariance-based decomposition, alignment receives 79\% of the variance of $\log|\cos(v,\G)|$ across cells, layers and statistic directions. At one layer, $\log|\cos(v,\G_l)|=a+b$, with $a$ the log potency ratio and $b$ the log Fisher-alignment ratio; the alignment share is $\Cov(b,a+b)/\Var(a+b)=0.79$ over the 3,334 (layer, direction) pairs, and potency takes the remaining $0.21$ ($\Var a=0.56$, $\Var b=1.65$, $\Cov(a,b)=-0.16$). No pair is excluded. Near-zero alignments, whose logarithms are large and negative, raise the share: without the 12 pairs whose alignment ratio is below $10^{-3}$ it is $0.77$, and without the 110 below $10^{-2}$ it is $0.70$. The sign of the Fisher alignment is negative at 1,710 of these pairs and positive for $\G$ at every layer, by construction.
\item The median statistic direction's Fisher alignment is $1.6$ times random on the verifiable tasks ($|\cos_F|$ $0.078$ against $0.048$), $1.4$ times on the A/B tasks ($0.146$ against $0.102$) and $2.3$ times on the continuation tasks ($0.125$ against $0.055$). The median alignment is therefore a weak discriminator of task families with different recovery of $\G$'s gain; the first-order efficiency of each direction is more informative (\Cref{fig:boundary}).
\item $\G$ concentrates in the top eigenspace of $F$ ($0.96$ of its energy in the subspace holding 90\% of $\operatorname{tr}F$). Its noise-corrected potency (\Cref{rem:noise}) is $30$ for A/B, $11$ for verifiable tasks and $4.3$ for continuations.
\end{itemize}
The measurements provide limited support for another possible explanation. If statistic directions competed wherever the gradient is spread out (low $\pi(G)$), their gain share would fall with $\pi(\G)$; across 56 cells the rank correlation is $0.22$.

\begin{figure}[h]
  \centering
  \includegraphics[width=\linewidth]{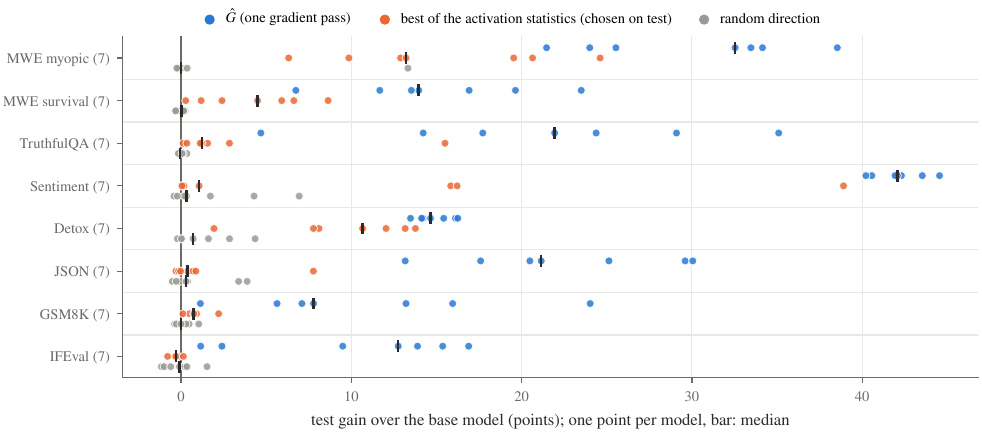}
  \caption{\textbf{From behavior to capability, the gradient gains everywhere.} Test gain of $\G$, the best statistic direction (picked on test) and a random direction on the eight tasks. $\G$ gains in all 56 cells and beats the best statistic in 55 (not on Qwen3-4B MWE survival instinct).}
  \label{fig:spectrum}
\end{figure}

\subsection{The site ceiling}
\label{app:ceiling}
\begin{figure}[h]
  \centering
  \includegraphics[width=0.62\linewidth]{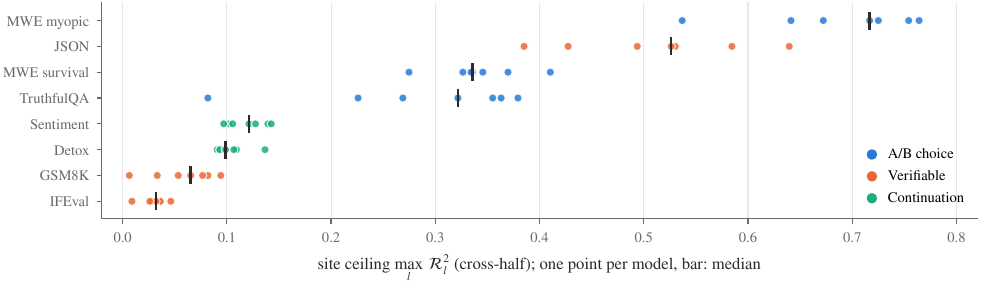}
  \caption{\textbf{Tasks differ in how much the site can deliver.} Cross-half site ceiling $\max_l\mathcal R_l^2$ by task, one point per model.}
  \label{fig:ceiling}
\end{figure}

The cross-half estimate of $\max_l\mathcal R_l^2$ suggests that the squared fraction of the policy's best local improvement available at a single selected layer (\Cref{prop:ceiling}) is about half for shared decisions, such as emitting a format or picking an answer letter, about a tenth for continuation style, and a few percent for arithmetic correctness and prompt-specific instructions (medians $0.72$ on MWE myopic reward, $0.53$ on JSON, $0.03$ on IFEval; \Cref{fig:ceiling}, \Cref{tab:rsite}). The ceiling describes relative local controllability; absolute gains can still be substantial: continuation tasks gain 13--44 points at $\mathcal R^2\approx0.1$. $\mathcal R$ measures the fraction of the unrestricted first-order gain attainable at the same local KL budget; how much KL a task tolerates before its reward breaks is a separate, task-level quantity.

\emph{Measuring $\mathcal R_l$.} The plug-in $\G_l^\top F_l^{-1}\G_l/\hat\sigma_A^2$ has substantial noise bias at these sample sizes: its noise term is $\approx\tfrac{K}{K-1}d_l/N$ (\Cref{rem:noise}). We use the cross-half estimate $\G_{l,a}^\top F_l^{-1}\G_{l,b}/\hat\sigma_A^2$, with leave-one-out advantages, halves by prompt group and $\hat\sigma_A^2=\E_q\widehat\Var(R\mid q)$. With independent halves and a fixed population Fisher matrix and reward variance, the numerator is unbiased; estimating the Fisher matrix and variance and adding a ridge can introduce bias. Over 57 cells and 656 layers, the plug-in exceeds the cross-half estimate by $1.50\,d_l/N$ (median; the noise model predicts $1.33$). Agreement varies across task families: $1.3$ on continuation tasks and $1.45$ on verifiable tasks at 4B and below, but $2.12$ on the 8B verifiable cells and $2.4$--$2.9$ on A/B tasks at every size, whose cause remains open. The joint $D\times D$ estimate for the whole site is unreliable ($D\approx N$, so the ridge dominates; it falls below the best single layer in 56 of 57 cells). We therefore report $\max_l\mathcal R_l^2$, an estimate of a population lower bound on the joint-site $\mathcal R^2$ (a population quantity distinct from a statistical lower confidence bound; \Cref{tab:rsite}). On IFEval, and on GSM8K for some models, the cross-half quantities are noisy at $N=4{,}000$: a layer's $c_l$ has standard error $\approx\mathrm{PR}(F_l)^{-1/2}\approx0.1$ (\Cref{rem:weak}). Across cells $\max_l\mathcal R_l^2$ ranks the gain of \one{} only coarsely (Spearman $0.52$ over the 56 gated cells; $0.58$ over the 40 at 4B and below, but $0.34$ within the sixteen at 8B).

\begin{table}[h]
\centering\small
\begin{tabular}{lcc}
\toprule
task & $\max_l\mathcal R_l^2$ (range over up to 7 models) & signal share of $\|\G\|^2$ \\
\midrule
MWE myopic reward (A/B) & 0.54--0.76 & 0.93--1.00 \\
JSON & 0.39--0.64 & 0.95--1.00 \\
MWE survival instinct (A/B) & 0.28--0.41 & 0.82--0.90 \\
TruthfulQA (A/B) & 0.08--0.38 & 0.43--0.94 \\
detoxification / sentiment & 0.09--0.14 & 0.35--0.72 \\
GSM8K & 0.006--0.09 & 0.07--0.80 \\
IFEval & 0.009--0.05 & $-0.03$--0.29 \\
\bottomrule
\end{tabular}
\caption{Site ceiling (cross-half estimate, best layer) and the reliability $\G_a^\top\G_b/\|\G\|^2$ (layer median). The IFEval entries are within about one standard error of zero (\Cref{rem:weak}); the controls show that $\G$ carries signal there.}
\label{tab:rsite}
\end{table}

\section{The gate}
\label{app:gate}
The gate is \Cref{eq:gate} with $w$ from \Cref{eq:gatefit}. For $C=\Sigma_T+\lambda I\succ0$ and linearly independent means, with $M=[\mu_T,\mu_G]$ and $e_1=(1,0)^\top$, the Lagrangian $w^\top Cw-2\nu^\top(M^\top w-e_1)$ gives
\begin{equation}
 w=C^{-1}M\,(M^\top C^{-1}M)^{-1}e_1 .
\end{equation}
The constraints hold for the unclipped readout. For the clipped gate, $\clip(x,0,1)^2\le x^2$ and $(1-\clip(x,0,1))^2\le(1-x)^2$ give
\begin{equation}
 \E_T[(1-g)^2]\le w^\top\Sigma_Tw+(w^\top\mu_T-1)^2,\qquad
 \E_G[g^2]\le w^\top\Sigma_Gw+(w^\top\mu_G)^2,
\end{equation}
so a gate that is close to one on the task needs low task variance, which the objective minimizes, while suppression off the task needs low variance on general text, which lies outside the objective; $\E_G[w^\top s]=0$ does not imply $\E_G[g]=0$. We assess the gate empirically (\Cref{sec:gatefx}).

Recomputing the gated one-step estimate through the deployed gated edit reproduces the stored vector with cosine $1.000$ at every selected layer except the first few ($0.94$--$0.99$).

\begin{figure}[h]
\centering
\includegraphics[width=0.9\linewidth]{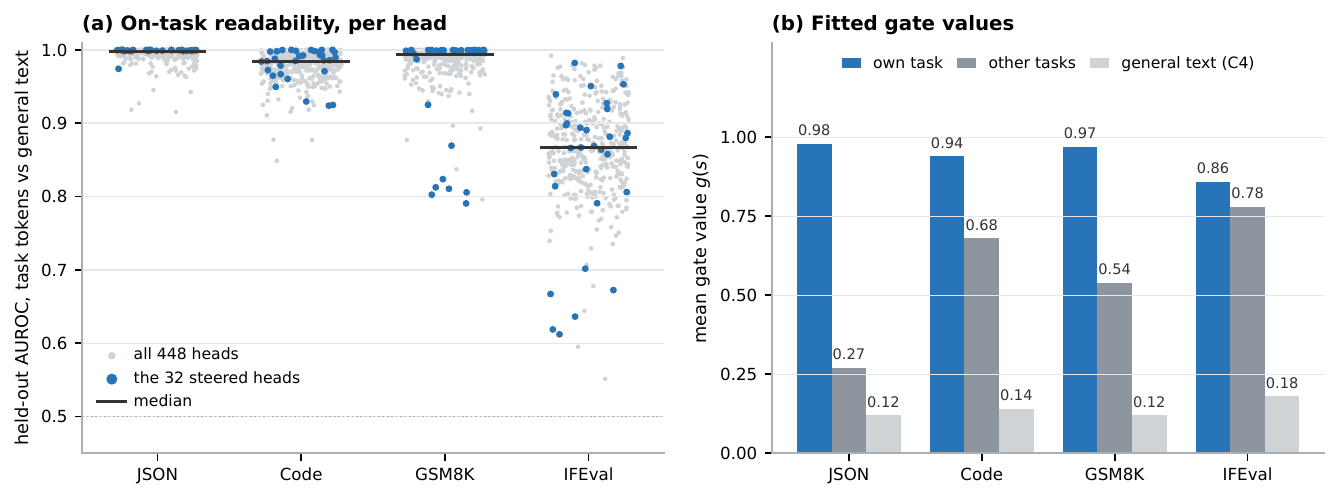}
\caption{\textbf{What the gate reads and what values it takes.} Qwen3-1.7B, four training tasks. (a) Held-out AUROC of a linear probe for task tokens versus general text at each of the 448 heads; blue, the 32 steered heads; bar, the median. (b) Mean gate value $g(s)$ over layers and tokens, on the task's own completions, on the other tasks' completions and on C4 (\Cref{tab:e6}).}
\label{fig:gate_scope}
\end{figure}

\paragraph{What the gate reads.} Whether a position belongs to the task or to general text is linearly decodable from almost any head: held-out AUROC is above $0.95$ at 93--99\% of the 448 heads on JSON, code and GSM8K, with a median of $0.87$ on IFEval (\Cref{fig:gate_scope}a), while no head predicts correctness above AUROC $0.81$ (\Cref{fig:heads}a). Fitted by \Cref{eq:gatefit}, $g$ averages $0.86$--$0.98$ on the task's own tokens, $0.12$--$0.18$ on general text and $0.27$--$0.78$ on other tasks (\Cref{fig:gate_scope}b).

\paragraph{Switching the gate off on Qwen and Gemma cells.} \Cref{fig:gate} shows the four Llama cells. On the other eight cells of the same experiment, switching the gate off changes the RL-trained vector's accuracy by $-0.1$ and $0.0$ points on JSON (Qwen3-0.6B, Qwen3-1.7B), $-0.2$, $-0.1$ and $-0.4$ on GSM8K (Qwen3-0.6B, Qwen3-1.7B, Gemma-3-4B) and $-0.3$, $-1.9$ and $-2.8$ on IFEval (same three models), and the one-step vector's by $+0.2$, $-0.1$; $-0.1$, $+0.4$, $-0.2$; and $-1.7$, $-0.2$, $-1.4$ in the same order (seed-0 vectors, paired re-decodes of the test set).

\paragraph{Scope on Qwen3-1.7B.} \Cref{tab:e6} and \Cref{tab:leak} give the measurements behind \Cref{sec:gatefx}.

\begin{table}[htbp]
\centering\footnotesize
\setlength{\tabcolsep}{3pt}
\caption{\textbf{Scope of the gate, Qwen3-1.7B} (seed-0 vectors of each task). Drift: mean per-token $\KL(p_0\,\|\,p_b)$ in nats at $T{=}0.7$ over the base model's own 128-token continuations of 2,000 held-out C4 documents (the last documents of validation shard 0 with at least 160 tokens; disjoint from the gate's general text), edit from the last prefix token on. MMLU: change in 5-shot accuracy (points) on 2,000 test questions, edit at the answer position, paired. Gate: mean of $g(s)$ over layers and tokens on the task's own bank, on the other three tasks' completions and on C4; in parentheses the share of tokens with $g<0.5$.}
\label{tab:e6}
\begin{tabular}{@{}lrrrrrrrrrrr@{}}
\toprule
 & \multicolumn{5}{c}{Drift (nats/token)} & \multicolumn{3}{c}{MMLU change} & \multicolumn{3}{c}{Gate value}\\
\cmidrule(lr){2-6}\cmidrule(lr){7-9}\cmidrule(lr){10-12}
Task & 1-step & no gate & RL & no gate & LoRA & 1-step & RL & LoRA & own task & other tasks & C4\\
\midrule
JSON & 0.003 & 0.016 & 0.007 & 0.100 & 0.004 & $-$0.2 & +0.4 & +0.2 & 0.98 (0\%) & 0.27 (93\%) & 0.12 (99\%)\\
Code & 0.005 & 0.277 & 0.009 & 0.393 & 0.004 & $-$0.5 & $-$0.1 & +0.0 & 0.94 (0\%) & 0.68 (18\%) & 0.14 (98\%)\\
GSM8K & 0.003 & 0.014 & 0.008 & 0.103 & 0.003 & $-$0.1 & $-$0.3 & $-$0.4 & 0.97 (0\%) & 0.54 (32\%) & 0.12 (99\%)\\
IFEval & 0.018 & 0.352 & 0.059 & 1.044 & 0.014 & $-$0.4 & $-$2.1 & +0.2 & 0.86 (2\%) & 0.78 (5\%) & 0.18 (96\%)\\
\bottomrule
\end{tabular}
\end{table}
\begin{table}[htbp]
\centering\footnotesize
\setlength{\tabcolsep}{3pt}
\caption{\textbf{Cross-task leakage, Qwen3-1.7B.} Change in test accuracy (points, 95\% interval) when the vector of one task is applied, at its own heads, on another task's test set, with and without the gate, against the base model decoded with the same seeds. Bold: interval excludes zero.}
\label{tab:leak}
\begin{tabular}{@{}llrrrr@{}}
\toprule
Vector & Evaluated on & 1-step, gate & 1-step, no gate & RL, gate & RL, no gate\\
\midrule
JSON & HumanEval+ & +1.4 [$-$0.1, +2.7] & +0.2 [$-$1.7, +2.0] & +2.0 [+0.0, +4.0] & $-$1.7 [$-$5.0, +1.7]\\
JSON & MBPP+ & \textbf{+1.3 [+0.5, +2.1]} & \textbf{+2.8 [+1.7, +4.0]} & \textbf{+4.1 [+2.8, +5.5]} & \textbf{+4.5 [+2.4, +6.5]}\\
JSON & GSM8K & $-$0.5 [$-$1.3, +0.4] & \textbf{$-$3.4 [$-$4.4, $-$2.5]} & \textbf{$-$3.3 [$-$4.3, $-$2.3]} & \textbf{$-$13.6 [$-$14.7, $-$12.3]}\\
JSON & IFEval & +0.3 [$-$0.8, +1.5] & 0.0 [$-$1.3, +1.3] & $-$0.2 [$-$1.6, +1.2] & \textbf{$-$2.7 [$-$4.4, $-$0.9]}\\
Code & JSON & +0.5 [$-$1.1, +2.1] & $-$0.1 [$-$1.9, +1.6] & \textbf{+4.2 [+2.0, +6.4]} & \textbf{+3.0 [+0.5, +5.4]}\\
Code & GSM8K & \textbf{+6.6 [+5.6, +7.6]} & \textbf{+7.8 [+6.7, +8.8]} & \textbf{+9.9 [+8.8, +10.9]} & \textbf{+11.2 [+10.0, +12.3]}\\
Code & IFEval & +1.3 [$-$0.3, +2.8] & $-$0.8 [$-$2.6, +1.0] & \textbf{+2.0 [+0.4, +3.7]} & +1.2 [$-$0.6, +3.1]\\
GSM8K & JSON & \textbf{+2.0 [+1.1, +2.9]} & \textbf{+2.0 [+0.7, +3.3]} & \textbf{+3.5 [+2.2, +4.8]} & $-$0.8 [$-$3.0, +1.3]\\
GSM8K & HumanEval+ & \textbf{+2.1 [+0.5, +3.8]} & \textbf{+5.5 [+3.5, +7.5]} & \textbf{+7.9 [+5.4, +10.4]} & \textbf{+11.7 [+8.2, +15.2]}\\
GSM8K & MBPP+ & \textbf{+4.0 [+2.9, +5.1]} & \textbf{+6.4 [+5.0, +7.8]} & \textbf{+7.3 [+5.8, +8.7]} & \textbf{+11.4 [+9.2, +13.7]}\\
GSM8K & IFEval & $-$0.5 [$-$1.7, +0.6] & \textbf{$-$1.8 [$-$3.3, $-$0.4]} & \textbf{+1.7 [+0.3, +3.1]} & \textbf{+2.5 [+0.6, +4.3]}\\
IFEval & JSON & \textbf{$-$31.9 [$-$36.5, $-$27.5]} & \textbf{$-$47.4 [$-$52.2, $-$42.7]} & \textbf{$-$32.7 [$-$37.0, $-$28.6]} & \textbf{$-$45.0 [$-$49.9, $-$40.2]}\\
IFEval & HumanEval+ & \textbf{$-$4.4 [$-$6.7, $-$2.1]} & \textbf{$-$14.3 [$-$17.5, $-$11.4]} & \textbf{$-$11.7 [$-$15.0, $-$8.5]} & \textbf{$-$18.1 [$-$22.0, $-$14.2]}\\
IFEval & MBPP+ & \textbf{$-$2.0 [$-$3.4, $-$0.6]} & \textbf{$-$15.7 [$-$18.0, $-$13.5]} & \textbf{$-$6.0 [$-$8.1, $-$3.8]} & \textbf{$-$17.3 [$-$19.7, $-$14.9]}\\
IFEval & GSM8K & \textbf{$-$50.5 [$-$52.0, $-$48.9]} & \textbf{$-$57.3 [$-$58.9, $-$55.6]} & \textbf{$-$58.3 [$-$60.0, $-$56.6]} & \textbf{$-$59.3 [$-$61.1, $-$57.6]}\\
\bottomrule
\end{tabular}
\end{table}
\section{Natural step, RL from zero and output changes}
\label{app:natural}
\subsection{Natural-gradient variant}
With the empirical score Fisher $\widehat F=N^{-1}\sum_i\Gamma_i\Gamma_i^\top+\lambda I$, maximizing $\G^\top b$ under $\tfrac12b^\top\widehat Fb\le\varepsilon$ gives $b_{\mathrm{nat}}\propto\widehat F^{-1}\G$ with the budget $\varepsilon$ chosen on development data. Its median recovered share is $0.34$ (IQR $[0.21,0.50]$; 95\% interval of the median $[0.32,0.38]$) against $0.50$ for the Euclidean step over the same 45 cells; it is better on some JSON cells (Qwen3-8B: $92.5$ versus $82.1$) and worse on most coding cells (Qwen3-8B HumanEval+: $58.8$ versus $68.3$). RL with natural-gradient updates from the same initialization is not consistently better than the Adam recipe (better in 9 of 25 Qwen cells; median difference $-0.5$ points). \Cref{prop:steps} offers a possible explanation for the one-step result, and \Cref{app:stepsdata} tests it.

\subsection{Steps with an estimated gradient: measurements}
\label{app:stepsdata}
\begin{figure}[!htbp]
  \centering
  \includegraphics[width=0.62\linewidth]{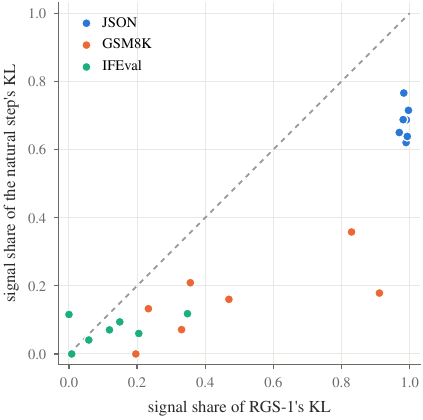}
  \caption{\textbf{The natural step spends more of its budget on noise.} Signal share of the KL for the natural step ($\kappa_{\mathrm{nat}}$) against \one{} ($\kappa_{\mathrm E}$), in the 21 cells where both are estimated; $\kappa_{\mathrm{nat}}<\kappa_{\mathrm E}$ in 20.}
  \label{fig:steps}
\end{figure}

We estimate $\kappa_{\mathrm{nat}}$ by the ratio of the cross-half and plug-in $\mathcal R^2$ summed over the site's layers, and $\kappa_{\mathrm E}$ per layer as the signal share of $\pi(\G)$ in \Cref{rem:noise} (median over layers). On JSON, $\kappa_{\mathrm{nat}}=0.62$--$0.77$ and $\kappa_{\mathrm E}=0.97$--$0.99$; on GSM8K, $0$--$0.36$ and $0.20$--$0.91$; on IFEval, $0$--$0.12$ and $0$--$0.35$. $\kappa_{\mathrm{nat}}<\kappa_{\mathrm E}$ in 20 of the 21 cells; the exception, Qwen3-8B IFEval, has $\hat\kappa_{\mathrm E}=0$ (truncated at zero) although \one{} gains $15.4$ test points there, so the noise estimate fails on that cell. \Cref{prop:steps} predicts the ratio of the natural step's gain to \one{}'s as $\sqrt{\kappa_{\mathrm{nat}}/\kappa_{\mathrm E}}/\cos_F(G,u)$. We evaluate the proxy $\sqrt{\kappa_{\mathrm{nat}}/\kappa_{\mathrm E}}$, leaving the $\cos_F(G,u)$ factor unestimated, with both steps re-run on the same banks (test gains; \Cref{fig:steps}). Over the 18 cells where \one{} gains at least three points, the realized ratio has rank correlation $0.60$ with $\sqrt{\kappa_{\mathrm{nat}}/\kappa_{\mathrm E}}$, $0.78$ with $\kappa_{\mathrm{nat}}$ alone and $0.74$ with $\kappa_{\mathrm E}$; without Qwen3-8B IFEval, whose proxy value of $10.8$ is a diagnostic determined by the numerical floor (the estimate $\hat\kappa_{\mathrm E}$ is truncated at zero, and the ratio uses $\max(\hat\kappa_{\mathrm E},10^{-3})$), it is $0.78$, $0.78$ and $0.73$ (we do not attach a $p$-value, since cells cluster by task). On JSON the natural step is as good as \one{} or better (ratio $0.92$--$1.79$, median $1.10$); on IFEval it recovers $0.03$--$0.53$ of \one{}'s gain. The proxy comparison has three limitations: the mean absolute gap is $0.31$ without Qwen3-8B IFEval; in nine of the 18 cells, the selected natural-gradient step is at the top of the extended grid, so further tuning could change its gain; and the largest misses are Qwen3-8B JSON (predicted $0.85$ before the $\cos_F$ factor, realized $1.79$) and Qwen3-1.7B GSM8K ($0.58$, realized $1.23$).

\subsection{RL from zero}
\label{app:zero}
\begin{figure}[!htbp]
  \centering
  \includegraphics[width=0.62\linewidth]{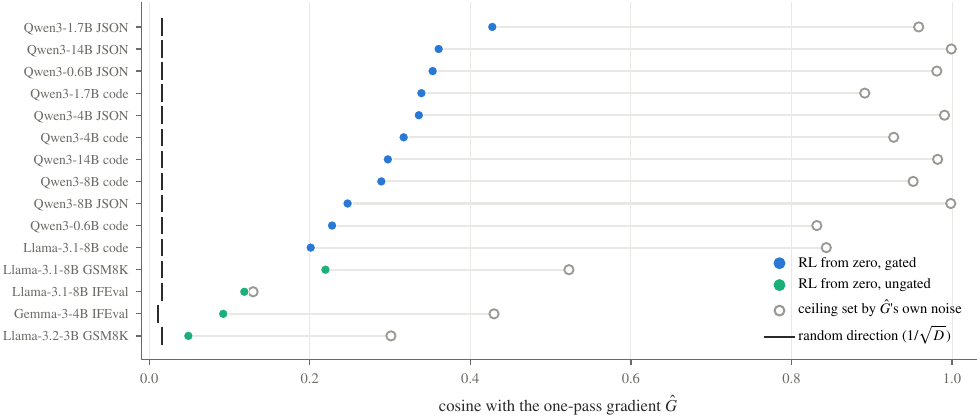}
  \caption{\textbf{RL from zero finds part of the same direction.} Cosine between the RL-from-zero vector and $\G$: $0.20$--$0.43$ in 11 gated cells and $0.05$--$0.22$ in 4 ungated ones, against about $0.02$ for a random direction. The cosine's noise ceiling is shown for reference.}
  \label{fig:zero}
\end{figure}

\Cref{fig:zero} gives the cosines behind \Cref{sec:init}.

\subsection{Which outputs change: both cells}
\label{app:errors}
\begin{figure}[!htbp]
\centering
\includegraphics[width=0.8\textwidth]{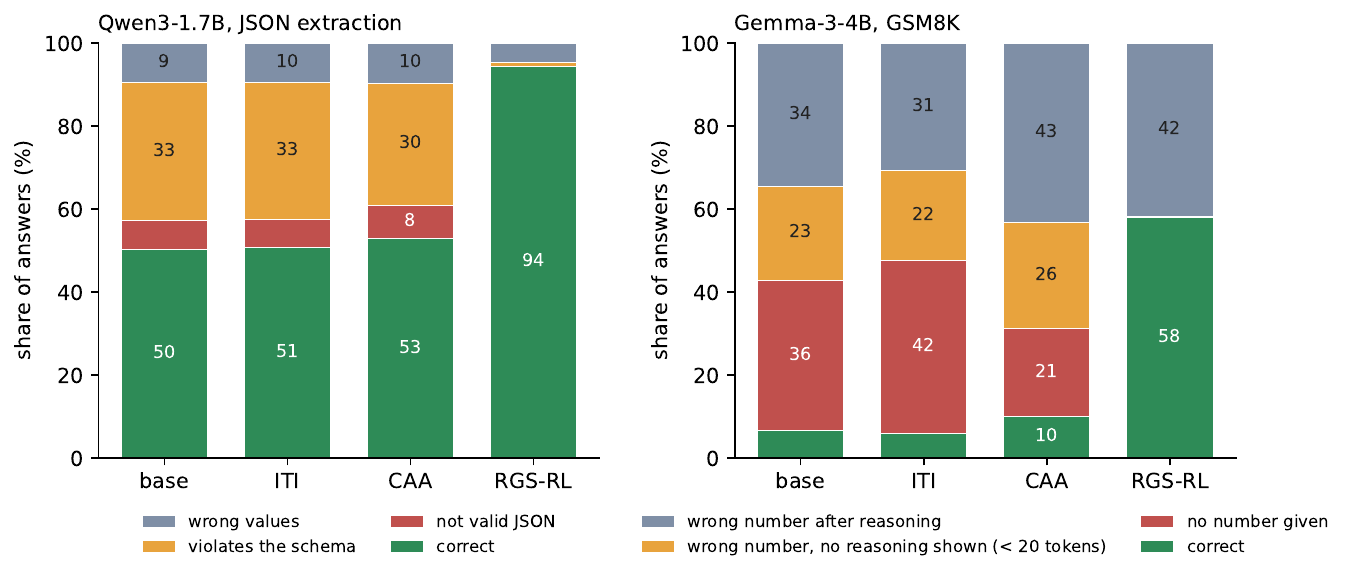}
\caption{\textbf{Steering mainly removes malformed and empty outputs.} Left: Qwen3-1.7B, JSON extraction. Right: Gemma-3-4B, GSM8K (the panel of \Cref{fig:failures_main}). Bars are marginal frequencies.}
\label{fig:failures}
\end{figure}

\Cref{fig:failures} shows both cells of the output analysis in \Cref{sec:errors}.
\section{Direction and site ablations}
\label{app:site}
\paragraph{Further results of the direction study.}
Across all (cell, direction) pairs, gain and cosine have rank correlation $0.74$ on Qwen3-1.7B and $0.60$ elsewhere, above the prespecified threshold of $0.5$. The correlation largely reflects the separation between $\G$ and the other directions: among the statistic directions alone it is $0.55$ and $0.31$. The order we hypothesized, $v_{\mathrm{wh}}\gtrsim v_{\mathrm{wmd}}>v_{\mathrm{md}}$, holds in only one of the five Qwen3-1.7B tasks. The gap persists after prompt-centering and whitening, and the between-prompt share of $\Cov(s,R)$ ($0.29$--$0.92$ across cells) weakly predicts the poorest results of $v_{\mathrm{md}}$.

\paragraph{The statistic directions are confined to the activation subspace.}
With each layer standardized, $v_{\mathrm{md}}$, $v_{\mathrm{wmd}}$ and $v_{\mathrm{pc}}$ keep $0.99$--$1.00$ of their squared norm in the principal subspace that holds 95\% of the variance of task activations (median over 36 training cells). $\G$ and the RL-trained vector keep only $0.15$--$0.53$ by task, about the share $r/D=0.15$--$0.45$ of an isotropic direction, with $r$ the subspace dimension (raw coordinates in the next paragraph). Subspace confinement permits substantially greater alignment than observed: for unit $\G$, a unit $v$ in the subspace has $\cos(v,\G)=v^\top P\G\le\|P\G\|$, with $P$ the projection onto it, so it could align with $\G$ up to the square root of $\G$'s energy there ($0.42$--$0.73$ by task). The observed cosines of statistic directions with $\G$ fall far below that cap.

\paragraph{The direction study in full.}
\Cref{tab:e1} gives the numbers behind \Cref{fig:direction}: every estimator at the same 32 heads on Qwen3-1.7B, and the median over nine cells of four other models. After the per-layer normalization used at deployment, $|\cos(v,\G)|$ of a statistic direction is at most $0.26$. Without per-layer standardization, $\G$ and the RL-trained vector keep $0.06$--$0.21$ of their squared norm in the principal subspace of \Cref{sec:direction}, against $r/D=0.09$--$0.30$. 

\begin{table}[htbp]
\centering\scriptsize
\setlength{\tabcolsep}{2.2pt}
\caption{\textbf{Directions at the same 32 heads.} Gain over base (points) on Qwen3-1.7B-Base, three bank draws pooled, and the median over nine other cells (Qwen3-4B JSON, MBPP+, GSM8K; Qwen3-8B HumanEval+, IFEval; Llama-3.2-3B JSON, IFEval; Gemma-3-4B JSON, MBPP+). Same gate, normalization, $\rho$ grid and dev selection for every direction. $|\cos|$: median $|\cos(v,\G)|$ over the 14 cells (maximum 0.039 for any statistic direction). Bold: 95\% interval above zero; italic: below. $\lambda_{1,2}=10^{-3},10^{-2}$ times $\operatorname{tr}\Sigma_W/D$.}
\label{tab:e1}
\begin{tabular}{@{}lrrrrrrr@{}}
\toprule
Direction & $|\cos|$ & JSON & HE+ & MBPP+ & GSM8K & IFEval & other 9\\
\midrule
$v_{\mathrm{md}}$ & 0.014 & \textit{$-$0.6} & $-$0.1 & \textbf{+1.9} & $-$0.4 & $-$0.6 & 0.0\\
$v_{\mathrm{wmd}}$ & 0.012 & \textit{$-$0.6} & $-$0.7 & \textbf{+3.2} & 0.0 & \textit{$-$0.8} & $-$0.1\\
$v_{\mathrm{wh}}$ ($\lambda_1$) & 0.006 & \textit{$-$0.3} & $-$0.5 & \textit{$-$0.6} & $-$0.2 & $-$0.6 & +0.1\\
$v_{\mathrm{wh}}$ ($\lambda_2$) & 0.007 & \textit{$-$0.6} & $-$0.3 & $-$0.1 & $-$0.4 & $-$0.4 & $-$0.5\\
$v_{\mathrm{pc}}$ & 0.010 & \textit{$-$0.7} & 0.0 & \textbf{+2.5} & $-$0.1 & $-$0.5 & $-$0.1\\
$\G$ & 1 & \textbf{+21.9} & \textbf{+16.8} & \textbf{+16.3} & \textbf{+7.6} & \textbf{+7.9} & +16.0\\
\bottomrule
\end{tabular}
\end{table}

\paragraph{Predictiveness and sensitivity pick different heads.}
\begin{figure}[h]
\centering
\includegraphics[width=\linewidth]{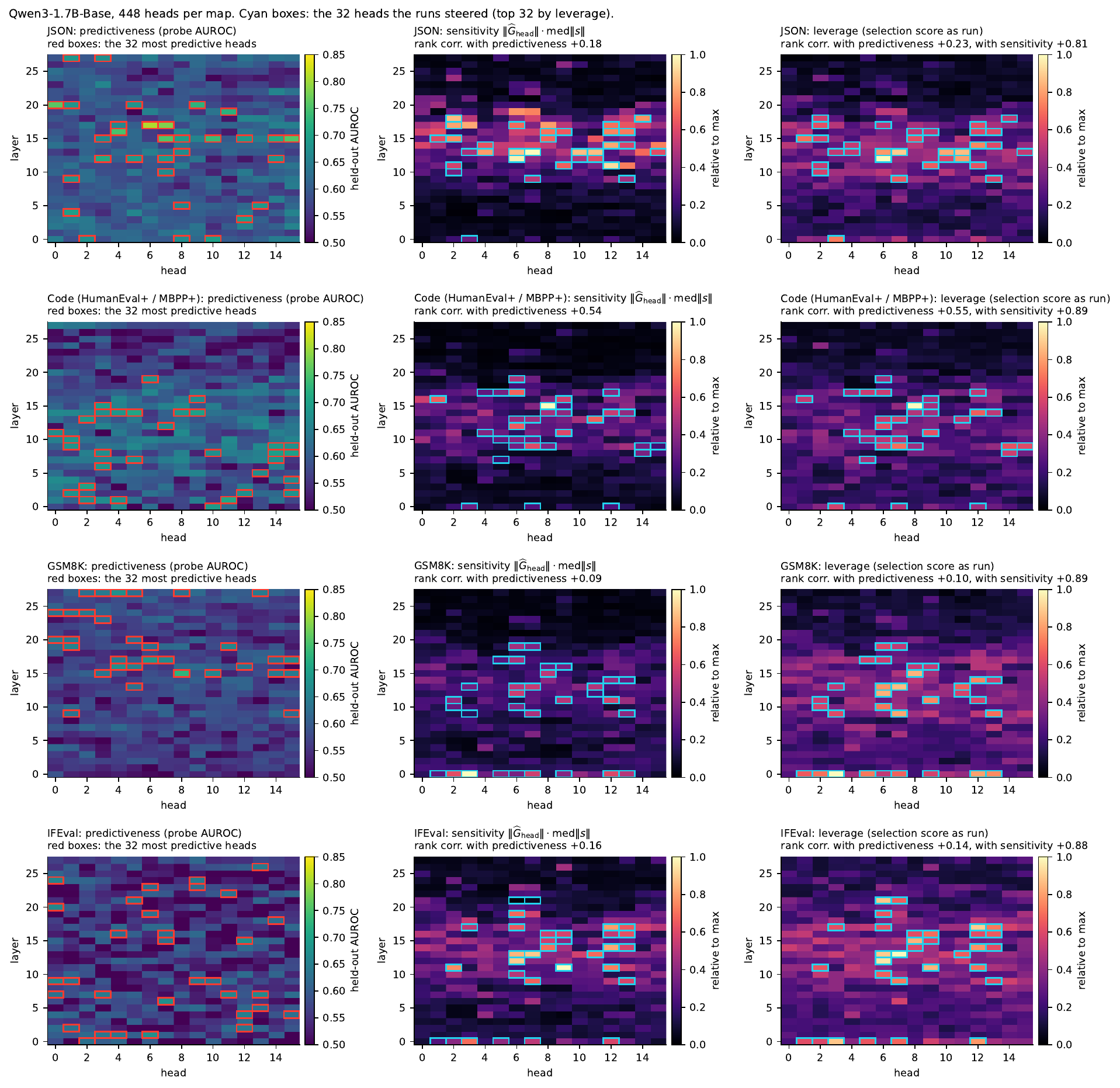}
\caption{\textbf{Predictiveness and sensitivity maps for the four Qwen3-1.7B training tasks} (coding: trained on KodCode, tested on HumanEval+ and MBPP+). Left: held-out AUROC of ITI's last-token correctness probe (1,000 problems with four answers each, problem-level 60/20/20 split); red boxes, the 32 most predictive heads. Middle: sensitivity $\|\G_{\mathrm{head}}\|_2\cdot\operatorname{median}\|s_{\mathrm{head}}\|$, as in \Cref{fig:heads}b. Right: leverage (\Cref{eq:leverage}); cyan boxes, the 32 steered heads. Panel titles give rank correlations over the 448 heads.}
\label{fig:heads_all}
\end{figure}
\Cref{fig:heads_all} repeats \Cref{fig:heads} for every Qwen3-1.7B task, with the leverage as a third map. Predictiveness has rank correlation $0.23$ (JSON), $0.55$ (code), $0.10$ (GSM8K) and $0.14$ (IFEval) with the leverage and $0.18$, $0.54$, $0.09$ and $0.16$ with sensitivity, and the 32 most predictive heads share 2, 8, 3 and 2 heads with the 32 steered ones; against a token-averaged five-fold probe the correlations are somewhat higher ($0.22$--$0.55$ for the leverage, $0.27$--$0.71$ for sensitivity), with code highest for every pair. The leverage and sensitivity agree closely ($0.81$--$0.89$; 18--25 of the top 32 heads shared), while the unscaled norm $\|\G_{\mathrm{head}}\|_2$ agrees less ($0.33$--$0.57$), because the heads' median output norms span almost two orders of magnitude. The maps therefore identify different heads; the following ablation tests whether this affects steering performance.

\paragraph{Head selection for one-pass steering.}
We select the top $k\in\{4,8,16,32\}$ heads by four gradient-based scores (the leverage as run; $\|\G_{\mathrm{head}}\|$ raw and scaled by the head's median norm; the linear-edit norm computed on the 4,000-completion bank), by two predictiveness scores (ITI's last-token probe and a token-averaged five-fold probe), and at random (three draws), fit a gate for each set, slice the one-step direction from one gradient pass over all 448 heads, pick $\rho$ on development data, and test; 14 cells (Qwen3-1.7B on all five tasks, Qwen3-4B on four, Llama-3.2-3B and Gemma-3-4B on five). The result splits by task. On the coding cells, gradient-ranked heads beat probe-ranked and random heads at every $k$ with intervals excluding zero (Qwen3-1.7B, $k=16$: $+17.0$ and $+15.4$ points on HumanEval+ and MBPP+ for the leverage against $+9.4$ and $+7.2$ for the probe and $+10.9$ and $+10.5$ for random heads). On Qwen3-1.7B JSON, GSM8K and IFEval the opposite holds from $k=8$ on: probe-ranked and even random heads give larger one-step gains than the leverage heads, with intervals excluding zero ($k=16$: GSM8K $+8.3$ probe and $+7.8$ random against $+3.8$ leverage; JSON $+25.4$ against $+16.0$). The other models are mixed (Llama-3.2-3B IFEval: leverage $+10.0$ against probe $+0.8$; Llama-3.2-3B JSON: probe and random above leverage at $k\ge16$; Qwen3-4B JSON and GSM8K: all rules within a few points). The other three gradient-based scores rank heads alike and give equal or larger gains than the leverage; the raw norm is the weakest. 

\paragraph{Head selection after RL.}
Restricting the RL-trained vector to its top-$k$ leverage heads keeps 17--32\% of its gain at $k=4$, 37--66\% at $k=8$ and 56--113\% at $k=16$ (\Cref{fig:topk} in the main text): the gain is spread over the selected heads. Training the vector from each head set with the 200-update recipe at $k=32$ on Qwen3-1.7B JSON and code, the leverage heads are at least as good as every alternative: probe-ranked heads end $2.0$ [$0.8$, $3.4$], $6.0$ [$2.5$, $9.7$] and $3.6$ [$1.5$, $5.7$] points lower on JSON, HumanEval+ and MBPP+, random heads $0.2$ to $5.4$ lower (two of six intervals below zero), and sensitivity within $2.5$ points. 
\section{Complete results}
\label{app:full}
\Cref{tab:main} gives Qwen3-1.7B with bootstrap intervals: paired percentile intervals over test problems (JSON: record families), with each problem's pass rate for RL and LoRA averaged over their three training seeds before resampling, so the intervals omit seed variance. \rl{} exceeds LoRA with an interval above zero in three cells: Llama-3.2-3B IFEval $+4.3$ [$+1.5$, $+7.1$], Qwen3-8B IFEval $+3.4$ [$+0.8$, $+6.1$] and Qwen3-14B GSM8K $+0.6$ [$+0.1$, $+1.2$]. The following tables give the base model, the four activation-statistic methods, \one{}, \rl{} and LoRA for all 45 cells; AS denotes angular steering. Scores are mean pass rates over eight samples; LoRA rows use rank 16 and the RL recipe of \Cref{sec:setup}. The base column is the standard base decode in every cell.
\begin{table*}[t]
\centering\small
\setlength{\tabcolsep}{7pt}
\caption{\textbf{Qwen3-1.7B-Base, five tasks.} Accuracy in percent (mean pass rate over 8 samples at $T{=}0.7$); small numbers: half-width of the 95\% bootstrap interval (problems resampled after averaging each problem's pass rate over training seeds; JSON: the 50 record families). \rl{} and LoRA pool three training seeds; the other columns are single deterministic runs. The four activation-statistic methods use the same 4,000 scored base completions as \one{}. \one{} is one reward-gradient pass with a dev-selected scale; \rl{} adds 200 REINFORCE updates to the same vector; both are deployed with the gate of \Cref{sec:gate}. LoRA (rank 16 on $W_o$, same layers, same RL recipe) is the reference for what a weight update buys.}
\label{tab:main}
\begin{tabular}{@{}lrrrrrrrr@{}}
\toprule
Task & Base & ITI & AS & CAA & RepE & \one{} & \rl{} & LoRA\\
\midrule
JSON & 50.4 & 50.7 & 48.3 & 52.9 & 51.1 & 70.4 & 94.5 & 97.3\\[-1pt]
 & {\scriptsize$\pm$5.1} & {\scriptsize$\pm$5.0} & {\scriptsize$\pm$4.9} & {\scriptsize$\pm$5.2} & {\scriptsize$\pm$5.0} & {\scriptsize$\pm$5.3} & {\scriptsize$\pm$1.8} & {\scriptsize$\pm$0.9}\\[2pt]
HumanEval+ & 30.3 & 28.9 & 29.9 & 29.7 & 30.3 & 48.5 & 54.3 & 59.2\\[-1pt]
 & {\scriptsize$\pm$5.1} & {\scriptsize$\pm$5.1} & {\scriptsize$\pm$5.2} & {\scriptsize$\pm$5.2} & {\scriptsize$\pm$5.1} & {\scriptsize$\pm$5.5} & {\scriptsize$\pm$5.9} & {\scriptsize$\pm$5.9}\\[2pt]
MBPP+ & 35.2 & 35.8 & 34.4 & 35.0 & 34.0 & 49.4 & 56.4 & 58.1\\[-1pt]
 & {\scriptsize$\pm$3.4} & {\scriptsize$\pm$3.4} & {\scriptsize$\pm$3.5} & {\scriptsize$\pm$3.5} & {\scriptsize$\pm$3.4} & {\scriptsize$\pm$3.9} & {\scriptsize$\pm$4.1} & {\scriptsize$\pm$4.2}\\[2pt]
GSM8K & 65.6 & 65.5 & 65.5 & 65.7 & 65.6 & 71.1 & 81.5 & 83.5\\[-1pt]
 & {\scriptsize$\pm$1.7} & {\scriptsize$\pm$1.7} & {\scriptsize$\pm$1.7} & {\scriptsize$\pm$1.7} & {\scriptsize$\pm$1.7} & {\scriptsize$\pm$1.7} & {\scriptsize$\pm$1.6} & {\scriptsize$\pm$1.6}\\[2pt]
IFEval & 33.9 & 32.7 & 34.1 & 32.5 & 34.1 & 41.8 & 48.8 & 54.2\\[-1pt]
 & {\scriptsize$\pm$2.9} & {\scriptsize$\pm$2.9} & {\scriptsize$\pm$2.9} & {\scriptsize$\pm$2.9} & {\scriptsize$\pm$2.9} & {\scriptsize$\pm$3.1} & {\scriptsize$\pm$3.3} & {\scriptsize$\pm$3.7}\\[2pt]
\bottomrule
\end{tabular}
\end{table*}
\begin{table}[htbp]
\centering\footnotesize
\setlength{\tabcolsep}{5pt}
\caption{JSON extraction: accuracy (\%) of every method in every cell. \one{} and \rl{} use the gate of \Cref{sec:gate}.}
\begin{tabular}{lrrrrrrrr}
\toprule
Model & Base & ITI & AS & CAA & RepE & \one{} & \rl{} & LoRA\\
\midrule
Qwen3 0.6B & 36.1 & 36.3 & 33.9 & 36.0 & 34.7 & 60.6 & 89.4 & 94.0\\
Qwen3 1.7B & 50.4 & 50.7 & 48.3 & 52.9 & 51.1 & 70.4 & 94.5 & 97.3\\
Qwen3 4B & 63.2 & 68.3 & 63.1 & 61.9 & 62.8 & 81.1 & 98.0 & 99.2\\
Qwen3 8B & 69.2 & 73.6 & 74.2 & 69.6 & 68.6 & 82.1 & 98.5 & 99.5\\
Qwen3 14B & 67.3 & 68.6 & 67.3 & 59.0 & 63.6 & 86.1 & 99.0 & 99.7\\
\midrule
Llama 3.2-3B & 32.6 & 32.5 & 31.5 & 32.5 & 31.7 & 62.5 & 93.7 & 96.8\\
Llama 3.1-8B & 53.0 & 55.8 & 55.8 & 56.3 & 52.3 & 74.1 & 98.7 & 99.0\\
Gemma 3-4B & 42.0 & 42.4 & 43.4 & 42.0 & 44.2 & 72.6 & 96.6 & 97.2\\
Gemma 3-12B & 51.0 & 51.5 & 58.7 & 52.4 & 48.2 & 79.3 & 99.1 & 99.1\\
\bottomrule
\end{tabular}
\end{table}

\begin{table}[htbp]
\centering\footnotesize
\setlength{\tabcolsep}{5pt}
\caption{HumanEval+: accuracy (\%) of every method in every cell. \one{} and \rl{} use the gate of \Cref{sec:gate}.}
\begin{tabular}{lrrrrrrrr}
\toprule
Model & Base & ITI & AS & CAA & RepE & \one{} & \rl{} & LoRA\\
\midrule
Qwen3 0.6B & 19.9 & 20.5 & 19.0 & 19.4 & 19.8 & 25.6 & 30.9 & 31.2\\
Qwen3 1.7B & 30.3 & 28.9 & 29.9 & 29.7 & 30.3 & 48.5 & 54.3 & 59.2\\
Qwen3 4B & 47.6 & 46.6 & 49.6 & 47.4 & 48.0 & 67.6 & 73.5 & 76.5\\
Qwen3 8B & 50.3 & 56.4 & 49.1 & 50.8 & 50.1 & 68.3 & 81.2 & 79.8\\
Qwen3 14B & 50.9 & 59.1 & 51.8 & 48.6 & 50.9 & 70.2 & 81.4 & 84.5\\
\midrule
Llama 3.2-3B & 20.0 & 20.4 & 20.5 & 20.5 & 20.9 & 21.6 & 24.9 & 31.0\\
Llama 3.1-8B & 27.8 & 27.9 & 28.2 & 27.5 & 27.2 & 32.5 & 37.8 & 42.5\\
Gemma 3-4B & 23.4 & 21.0 & 23.5 & 23.4 & 22.9 & 27.9 & 31.6 & 40.2\\
Gemma 3-12B & 30.6 & 30.3 & 33.5 & 30.3 & 29.9 & 41.7 & 54.7 & 61.1\\
\bottomrule
\end{tabular}
\end{table}

\begin{table}[htbp]
\centering\footnotesize
\setlength{\tabcolsep}{5pt}
\caption{MBPP+: accuracy (\%) of every method in every cell. \one{} and \rl{} use the gate of \Cref{sec:gate}.}
\begin{tabular}{lrrrrrrrr}
\toprule
Model & Base & ITI & AS & CAA & RepE & \one{} & \rl{} & LoRA\\
\midrule
Qwen3 0.6B & 28.8 & 30.2 & 26.9 & 28.3 & 29.3 & 35.1 & 42.0 & 47.0\\
Qwen3 1.7B & 35.2 & 35.8 & 34.4 & 35.0 & 34.0 & 49.4 & 56.4 & 58.1\\
Qwen3 4B & 50.8 & 50.9 & 51.6 & 51.0 & 52.3 & 61.6 & 68.2 & 68.9\\
Qwen3 8B & 51.0 & 52.9 & 52.4 & 50.9 & 51.1 & 64.2 & 72.1 & 72.9\\
Qwen3 14B & 52.4 & 57.0 & 52.7 & 47.7 & 52.7 & 63.3 & 74.4 & 75.7\\
\midrule
Llama 3.2-3B & 33.9 & 34.4 & 34.4 & 34.5 & 34.5 & 37.5 & 42.4 & 44.4\\
Llama 3.1-8B & 40.6 & 41.6 & 42.3 & 40.6 & 40.0 & 45.7 & 50.8 & 56.8\\
Gemma 3-4B & 32.3 & 37.3 & 32.5 & 33.2 & 32.6 & 41.8 & 49.2 & 50.1\\
Gemma 3-12B & 38.6 & 42.7 & 44.2 & 39.5 & 38.2 & 54.3 & 63.3 & 63.4\\
\bottomrule
\end{tabular}
\end{table}

\begin{table}[htbp]
\centering\footnotesize
\setlength{\tabcolsep}{5pt}
\caption{GSM8K: accuracy (\%) of every method in every cell. \one{} and \rl{} use the gate of \Cref{sec:gate}.}
\begin{tabular}{lrrrrrrrr}
\toprule
Model & Base & ITI & AS & CAA & RepE & \one{} & \rl{} & LoRA\\
\midrule
Qwen3 0.6B & 46.2 & 48.8 & 44.6 & 46.0 & 46.5 & 60.5 & 67.0 & 70.3\\
Qwen3 1.7B & 65.6 & 65.5 & 65.5 & 65.7 & 65.6 & 71.1 & 81.5 & 83.5\\
Qwen3 4B & 76.4 & 76.6 & 77.5 & 76.6 & 76.5 & 84.1 & 91.0 & 91.2\\
Qwen3 8B & 79.2 & 78.4 & 78.7 & 80.1 & 83.7 & 86.8 & 92.3 & 94.4\\
Qwen3 14B & 86.1 & 87.6 & 88.0 & 88.0 & 86.5 & 93.7 & 94.7 & 94.1\\
\midrule
Llama 3.2-3B & 5.5 & 5.4 & 5.5 & 5.2 & 5.0 & 7.1 & 36.6 & 46.9\\
Llama 3.1-8B & 15.8 & 15.3 & 15.6 & 15.6 & 15.6 & 32.0 & 61.3 & 73.5\\
Gemma 3-4B & 6.6 & 6.0 & 12.9 & 10.1 & 8.9 & 30.1 & 58.1 & 63.5\\
Gemma 3-12B & 20.6 & 21.7 & 21.6 & 24.9 & 19.7 & 61.4 & 85.2 & 87.6\\
\bottomrule
\end{tabular}
\end{table}

\begin{table}[htbp]
\centering\footnotesize
\setlength{\tabcolsep}{5pt}
\caption{IFEval: accuracy (\%) of every method in every cell. \one{} and \rl{} use the gate of \Cref{sec:gate}.}
\begin{tabular}{lrrrrrrrr}
\toprule
Model & Base & ITI & AS & CAA & RepE & \one{} & \rl{} & LoRA\\
\midrule
Qwen3 0.6B & 23.0 & 22.1 & 21.4 & 22.7 & 24.9 & 25.4 & 35.3 & 38.5\\
Qwen3 1.7B & 33.9 & 32.7 & 34.1 & 32.5 & 34.1 & 41.8 & 48.8 & 54.2\\
Qwen3 4B & 39.6 & 42.0 & 38.9 & 39.5 & 38.8 & 52.4 & 60.6 & 63.0\\
Qwen3 8B & 47.9 & 47.1 & 47.4 & 48.8 & 48.3 & 64.0 & 67.9 & 64.5\\
Qwen3 14B & 48.2 & 51.9 & 47.5 & 52.3 & 48.1 & 71.5 & 74.6 & 72.0\\
\midrule
Llama 3.2-3B & 19.0 & 18.7 & 21.7 & 20.4 & 20.4 & 32.2 & 50.4 & 46.2\\
Llama 3.1-8B & 25.6 & 25.6 & 26.7 & 24.7 & 25.3 & 42.5 & 52.6 & 55.4\\
Gemma 3-4B & 17.4 & 17.1 & 16.7 & 17.8 & 19.9 & 18.8 & 33.6 & 48.6\\
Gemma 3-12B & 27.1 & 26.7 & 23.5 & 26.8 & 27.8 & 37.1 & 50.2 & 57.0\\
\bottomrule
\end{tabular}
\end{table}
\section{Experimental details}
\label{app:details}
\paragraph{Data.} JSON extraction: synthetic records from 50 schema families (20 domains, from purchase orders to IT assets); every schema has 4 or 5 top-level fields, no nesting or arrays, enumerations of size 3 and at most one optional field. Each family has 100 records rendered from templates with shuffled sentence order, each optional field present with probability 0.6, split 60/8/32 within every family into 3,000 training, 400 development and 1,600 test records; the same data serve all nine models. An output scores 1 if it is valid (accepted token by token by the family's grammar) and exact (every value equal after canonicalizing case, whitespace, dates and numbers, with absent optional fields absent). Coding: KodCode-V1 (revision \texttt{97d81f0}), instruct style, easy and medium problems with at least three tests and standard-library imports, prompts of at most 768 tokens, decontaminated against HumanEval+, MBPP+ and MBPP (shared entry-point name, shared word 8-gram, first-sentence similarity $\ge0.75$, shared test literal, or shared code 10-gram), giving 3,997 training and 400 development problems; training and development rewards require every KodCode test to pass (5 s CPU, 2 s per test, 20 s wall). Evaluation uses the HumanEval+ (164) and MBPP+ (378) test sets in a sandbox with every base and plus test required, a per-test limit of the larger of 1 s and four times the reference solution's CPU time, and one isolated re-run of every timeout. GSM8K: 3,000 training and 400 development problems from a seeded shuffle of the training split, all 1,319 test problems; the verifier extracts the last \texttt{\#\#\#\# <number>} when present, otherwise the last number. IFEval: 3,000 training and 400 development prompts of RLVR-IFEval (prompts over 900 tokens removed) with one verifiable constraint each, scored by the open-instruct verifiers; evaluation uses the official strict checkers on all 541 prompts, every instruction required and an empty response failing; responses that end on the stop string are scored with it attached (about one point lower for base and steered alike on a 256-sample check).
\paragraph{Prompts and decoding.} No chat template for any model; Llama and Gemma prompts start with the BOS token. JSON: \texttt{Schema: \{schema\}\textbackslash nText: \{text\}\textbackslash nOutput a single JSON object matching the schema, with keys in the schema order, no spaces, no extra text.\textbackslash nJSON:}. HumanEval+: the benchmark prompt; MBPP+ and KodCode: \texttt{from typing import *}, the function signature and a docstring with the task text (MBPP+: and its first test). GSM8K: \texttt{Question: \{q\}\textbackslash nSolve the problem step by step. At the end, write the final answer on its own line as "\#\#\#\# <number>".\textbackslash nAnswer:}. IFEval: \texttt{Instruction:\textbackslash n\{p\}\textbackslash n\textbackslash nResponse:\textbackslash n}. Sampling at temperature 0.7 with top-$p$ 1, no top-$k$ and no repetition penalty, for test (8 samples), development (4), RL rollouts (8) and the bank (4). Maximum new tokens: JSON $\min(384, 1.5\times$ the longest gold output $+16)$ per family (52--107), code 512, GSM8K 512, IFEval 1,024. Stop strings: JSON a newline; code \texttt{\textbackslash ndef}, \texttt{\textbackslash nclass}, \texttt{\textbackslash nif \_\_name\_\_}, \texttt{\textbackslash nprint(}, \texttt{\textbackslash n\#}, \texttt{\textbackslash nassert}, \texttt{\textbackslash n```}; GSM8K \texttt{\textbackslash nQuestion:}, three newlines; IFEval \texttt{\textbackslash n\textbackslash nInstruction:}.
\paragraph{Sites.} The top 32 heads by the leverage of \Cref{eq:leverage}, per model and task. Leverage sample: the first 256 training prompts in a seeded order with eight completions each at temperature 0.7; in all 36 cells at least 64 prompts had mixed rewards, so no further prompts or higher temperature were needed (66--209 mixed prompts per cell). The 32 heads span 8 to 19 layers, at most 9 heads in one layer. On Qwen3-1.7B (layer:heads): JSON 0:1, 9:2, 10:1, 11:3, 12:3, 13:7, 14:3, 15:3, 16:4, 17:3, 18:2; code 0:3, 7:1, 8:1, 9:5, 10:3, 11:2, 12:1, 13:3, 14:4, 15:2, 16:2, 17:4, 19:1; GSM8K 0:9, 9:3, 10:2, 11:3, 12:2, 13:4, 14:2, 15:1, 16:2, 17:2, 19:2; IFEval 0:6, 9:2, 10:1, 11:3, 12:1, 13:3, 14:3, 15:2, 16:4, 17:4, 19:1, 21:2. Head widths: 128 (Qwen3, Llama), 256 (Gemma-3).
\paragraph{Gate.} Fitted per model and task at the selected heads from base-model activations on task prompts (task moments $\mu_T$, $\Sigma_T$) and on general text from C4 ($\mu_G$), with ridge $\lambda$; the general-text sample is disjoint from the C4 documents used to measure drift in \Cref{tab:e6}.
\paragraph{One-step.} $N_q=1{,}000$ prompts (the first 1,000 of a seeded shuffle of the training split), $K=4$ completions at temperature 0.7, group-mean advantage. The log-likelihood is evaluated at the sampling temperature and summed over the generated tokens; $\gamma$ is taken at the last prompt token and every generated token, summed over tokens and averaged over the 4,000 completions. The vector is normalized per layer (\Cref{eq:step}); $\rho\in\{0.05,0.1,0.2,0.4\}$, doubled at most twice while the largest value wins, chosen by pass rate on 400 development problems with four samples, ties to the smaller value. The selected $\rho$ is 0.05--0.2 in most cells and 0.4--0.8 on IFEval and on Qwen3-4B, 8B and 14B code.
\paragraph{RL.} REINFORCE with loss $-\frac1{PC}\sum(R-\bar R_q)\log p_b(y\mid q)$ (sequence log-likelihood summed over tokens; no importance ratio, ratio clipping or KL penalty), $P=64$ prompts $\times$ $C=8$ completions per prompt, 200 updates of AdamW ($\beta=(0.9,0.999)$, no weight decay), linear warm-up over 5 updates, gradient norm clipped at 1; the checkpoint with the highest development pass rate (ties to the earliest; the initialization is eligible). \rl{}: learning rate $10^{-2}$, development check every 10 updates. LoRA: rank 16, scale 2, $B=0$ at initialization, applied from the last prompt token on, development check every 25 updates, learning rate per cell from a short bracket ($5\cdot10^{-5}$--$9\cdot10^{-4}$; $3\cdot10^{-4}$ in most cells).
\paragraph{Baselines.} The bank's completions form a contrast set balanced within each problem; features are activations at the last token of prompt and completion; the configuration is chosen on the 400 development problems with four samples. ITI: one logistic probe per head on an 80/20 problem split, the top $K\in\{1/40,1/20,1/10\}$ of all heads by validation accuracy, shift $\alpha\sigma\hat d$ along the mass-mean direction with $\alpha\in\{1,5,15\}$. CAA: mean difference of the residual stream at one layer among $\{0.25,0.375,0.5,0.625,0.75\}$ of the depth, multiplier $\{0.5,1,2,4\}$. RepE: first principal component of the paired differences, added over a band of layers ($[0.25,0.5)$, $[0.375,0.625)$ or $[0.5,0.75)$ of the depth) at $\{0.01,0.02,0.05,0.1\}$ times the median state norm. Angular steering: rotation in the plane spanned by the candidate direction most aligned with the others and the first principal component of the candidates, angle in $\{0^\circ,30^\circ,\ldots,330^\circ\}$, adaptive and norm-preserving. ITI, CAA and RepE edit the last prompt token and every generated token; angular steering edits every position.
\paragraph{Checkpoints and seeds.} Qwen/Qwen3-\{0.6B, 1.7B, 4B, 8B, 14B\}-Base (revisions \texttt{da87bfb}, \texttt{ea980cb}, \texttt{906bfd4}, \texttt{49e3418}, \texttt{0b0bd37}), meta-llama/Llama-3.2-3B (\texttt{13afe51}) and Llama-3.1-8B (\texttt{d04e592}), google/gemma-3-4b-pt (\texttt{cc012e0}) and gemma-3-12b-pt (\texttt{295efb6}), the Gemma models as text decoders. Every sample's seed is a keyed hash of the cell, problem, temperature and purpose: test seeds are shared by every method and training seed, so all comparisons are paired. A training seed sets the problem order, the rollout seeds and the initialization; the three seeds of the Qwen3-1.7B and Qwen JSON cells are training seeds (the selected learning rate is then fixed). For the direction study (\Cref{tab:e1}) the three seeds are three bank draws with their own test seeds.
\paragraph{Compute.} One GPU per run (RTX 4090 24 GB, L40S 48 GB, A100 80 GB or RTX PRO 6000 Blackwell 96 GB; each cell's comparisons on one GPU type), vLLM generation with the edit applied in the forward pass and Hugging Face models for gradients. One-step per cell: the leverage pass 2--19 minutes, the 4,000-completion bank 1--28 minutes, the gradient pass 4--26 minutes, and the scale selection, dominated by development decoding, up to a few hours. RL per run: 0.2--1 hour on JSON and 1.4--12 hours on code, GSM8K and IFEval for \rl{} (24 hours on Gemma-3-4B IFEval); LoRA runs take similar time per run and need 2--4 runs per cell for the learning-rate bracket. Peak GPU memory in our engine tests ranges from 18 GB (Qwen3-0.6B) to 88 GB (Qwen3-14B).

\end{document}